\documentclass[lettersize,journal]{IEEEtran}
\usepackage{amsmath,amsfonts}
\usepackage{algorithmic}
\usepackage{algorithm}
\usepackage{array}
\usepackage[caption=false,font=normalsize,labelfont=sf,textfont=sf]{subfig}
\usepackage{textcomp}
\usepackage{stfloats}
\usepackage{url}
\usepackage{verbatim}
\usepackage{graphicx}
\usepackage{multirow}
\usepackage{cite}
\begin{document}

\title{A Layered Taxonomy for Industrial Mobile Robots: \\ Determine What Robot Suits Your Requirements}

\author{Sven Franke$^{1}$, Christopher Reining$^{1,2}$, Annika Riebeling$^{1}$, Jana Jost$^{3}$,\\ Domenik Kaever$^{4}$ and Alice Kirchheim$^{1,2}$ 
\thanks{$^{1}$Department of Mechanical Engineering, TU Dortmund University, 44227 Dortmund, Germany
        {\tt\small sven.franke@tu-dortmund.de, christopher.reining@tu-dortmund.de, annika.riebeling@tu-dortmund.de, alice.kirchheim@tu-dortmund.de}}%
\thanks{$^{2}$Fraunhofer\,Institute\,for\,Material\,Flow\,and\,Logistics\,IML,\,44227\,Dortmund, Germany
        {\tt\small christopher.reining@iml.fraunhofer.de, alice.kirchheim@iml.fraunhofer.de}}%
\thanks{$^{3}$Institute of Logistics Engineering, Hamburg University of Technology, 21079 Hamburg, Germany
        {\tt\small jana.jost@tuhh.de}}%
\thanks{$^{4}$Institute of Logistics Engineering, Graz University of Technology, 8010 Graz, Austria
        {\tt\small domenik.kaever@tugraz.at}}%
}



\maketitle

\begin{abstract}
The growing relevance of industrial mobile robots in production and logistics requires a consistent conceptual basis for system classification and comparison. 
However, the terms mobile robot (MR), automated guided vehicle (AGV), and autonomous mobile robot (AMR) are used with vague and ambiguous boundaries. 
Existing definitions and taxonomies frequently rely on coarse characteristics, combine different abstraction levels, or represent autonomy as a binary property, thereby preventing reproducible classification. 
With this work we contribute a comprehensive taxonomy for industrial mobile robots that systematically separates and relates industrial applications, operational tasks, robot actions, capabilities, and hardware.
The taxonomy is developed through the Extended Taxonomy Design Process, combining iterative empirical-to-conceptual and conceptual-to-empirical cycles. 
Its empirical basis covers product descriptions from leading industrial robot manufacturers, supplemented by standards and scientific literature. 
Further novelty comprises the evaluation classifications of nine real robots and a independent application of the taxonomy by twelve raters.
The evaluation yields 86.1\% consistency with the manufacturers' term classifications and rater agreement Fleiss' $\kappa=0.636$, and identifies ambiguities in manufacturer descriptions concerning autonomy and control allocation. 
These results indicate that the taxonomy supports consistent classification while making insufficiently documented robot capabilities explicit.
\end{abstract}

\def\abstractname{Note to Practitioners}
\begin{abstract}
Small and medium-sized enterprises still face difficulties adopting industrial mobile robots because the market offers a large and technologically diverse range of systems, while terms such as mobile robot (MR), automated guided vehicle (AGV), and autonomous mobile robot (AMR) create inconsistent expectations. 
This paper provides a taxonomy that connects industrial applications and operational tasks with the required robot actions, capabilities, and hardware. 
Practitioners can therefore begin with what a robot must accomplish and derive the attributes that are actually needed, instead of selecting a product primarily by its commercial label. 
The taxonomy can be applied in early project planning, robot comparison, tendering, and the preparation of requirement specifications. 
The most technologically advanced system is not necessarily the most suitable or economical solution for a particular process.
MR integration also involves stakeholders with different perspectives, including operators, manufacturers, system integrators, fleet management and IT providers, safety specialists, and operational employees. 
The proposed structure provides them with a shared vocabulary for communicating requirements and aligning expectations before procurement and implementation.
The taxonomy supports decision-making and guides through the robot planning such as known buyers guides for consumer products or election tools. 
Its evaluation is limited to selected robots, and focuses on industrial mobile robots. 
Future work will extend the evaluation to additional robots, categories and sectors and translate the taxonomy into a digital decision-support tool for creating and evaluating tender and specification documents.
\end{abstract}


\section{Introduction} \label{sec:introduction}
\IEEEPARstart{T}{he} worldwide market for industrial robotics is experiencing sustained growth, and further increases in market revenue and robot deployments are expected \cite{statista2026industrialrobotics}. 
Relevant sectors include energy and utilities, industrial automation, automotive, heavy machinery, and transport and logistics \cite{blackberry2025roboticsindustries}. 
Major drivers for deploying robots are technological advances, improved occupational safety, higher quality and process consistency, cost reduction and workforce shortage \cite{blackberry2025roboticsdeployment,heidelberg2024smes}. 
By adding locomotion, industrial robots extend their operating range beyond stationary work cells and become mobile robots capable of connecting spatially and temporally distributed production and logistics processes. 
The market for such robots is also growing \cite{statista2026industrialrobotics}. 
In this context, the terms \emph{Mobile Robot} (MR), \emph{Automated Guided Vehicle} (AGV), and \emph{Autonomous Mobile Robot} (AMR) have become widely established.
Databases already list more than 200 manufacturers of MRs, AGVs, and AMRs, each of which has several robots in its product portfolio \cite{agvnetwork}.

However, the products offered by manufacturers and their advertised capabilities create a diverse range of expectations regarding these terms \cite{10.3389/frobt.2026.1837981}.
Similar robots may be assigned different, possibly colloquial labels, whereas technically different systems may be marketed under the same term. 
Consequently, the terminology is characterized by vagueness and ambiguity. 
It is imperative to address this issue as MR, AGV, and AMR are used as condensed descriptions of expected robot properties in research, technology selection, procurement, and system integration. 
If these expectations are not aligned, unsuitable systems may be selected, requirements may remain incomplete, and scientific or commercial solutions may be compared on an inconsistent basis. 
Despite the widespread use of the three terms, it is therefore still not possible to classify industrial MRs unambiguously based on the established terminology alone.

Several definitions and taxonomies have already been proposed for MRs, AGVs, and AMRs, as discussed in Section~\ref{sec:literature}.
Some provide only broad characteristics, such as fixed guidance or autonomous navigation, without translating them into operational classification criteria. 
Others combine applications, navigation principles, capabilities, and technical components within the same classification level. 
Moreover, autonomy is frequently represented as a binary property, although it results from the interaction of multiple capabilities and their allocation between the robot, external control systems, and the infrastructure \cite{jahn2020taxonomy}. 
To the best of our knowledge, no existing taxonomy has been systematically evaluated by classifying real robots and examining whether independent users arrive at consistent results.

The goal of this paper is therefore to develop and evaluate a comprehensive taxonomy for MR, AGV, and AMR that enables their unambiguous and practically applicable classification. 
Using the taxonomy, individual robot models can be classified into the MR, AGV, and AMR categories (for example, based on an existing data sheet), or requirements can be defined from a process-oriented perspective to first determine the required robot class and, ultimately, identify possible robot models.
Accordingly, various levels, ranging from the application to processes, capabilities, and the hardware used, should be linked in order to establish a clear classification.

Rather than adopting existing definitions as given, this study follows the approach of conceptual engineering, which adjusts a conceptual repertoire to overcome deficits of existing concepts and to develop concepts that are theoretically and practically useful \cite{burgess2020conceptual}. 
The taxonomy is developed using the Extended Taxonomy Design Process (ETDP) proposed by Kundisch et al. \cite{kundisch2022update}, which extends the taxonomy development method of Nickerson et al. \cite{nickerson2013method}. 
In this way, the method is applied, and we provide a practical example of the individual phases as well as a transferable approach for other areas.
The development is motivated empirically by the product portfolios and technical descriptions of key industrial robot manufacturers and conceptually by scientific literature and relevant regulations, certifications, and infrastructure requirements. 
The resulting taxonomy is evaluated by classifying real robots and by raters with and without knowledge about robots that were not involved in creating the taxonomy, who apply it to assess its applicability and the consistency of the classification.
This work makes three contributions:
\begin{enumerate}
    \item a layered taxonomy separating industrial applications, operational tasks, robot actions, capabilities, and hardware,
    \item explicit mappings between adjacent levels and operational criteria for applying the MR, AGV, and AMR definitions, and
    \item an exploratory evaluation using nine commercial robots and an independent rater study.
\end{enumerate}

The remainder of this paper is organized as follows. 
Section\,\ref{sec:literature} reviews existing taxonomies and, in addition, factors that influence the classification of the terms MR, AGV and AMR. 
Section\,\ref{sec:method} describes the method used and its phases.
Section\,\ref{sec:taxonomy} presents the taxonomy across industrial applications, operational tasks, robot actions, capabilities, and hardware. 
Section\,\ref{sec:evaluation} describes its validation using robot classifications and independent raters. 
Section\,\ref{sec:discussion} discusses the results, implications, and highlights gaps in which parts of industrial processes are not yet covered by MRs, AGVs, and AMRs. 
Section\,\ref{sec:conclusion} concludes the paper and shows directions for future research.

\section{Background and Related Work} \label{sec:literature}
A meaningful comparison of existing classification approaches first requires a clear definition of the classified object and its system boundary. 
This section therefore distinguishes the individual industrial MR from the MR system in which its functions are realized. 
It subsequently examines external factors that constrain the design and operation of such systems before comparing existing taxonomies and deriving the research gap addressed by this work.

\subsection{Industrial Mobile Robots and System Traits}
The expression MR is attested as early as 1940, while AGV and AMR appeared in the literature by 1974 and 1978, respectively.
The first industrial robot was deployed in 1961, whereas the first deployed MR was documented in 1984 and is recognized as the first mobile intelligent robot \cite{james1940moon,thomas1974longitudinal,belenkov1978adaptive,gasparetto2018unimate,center1984shakey}.
In today's industrial environments, robots are predominantly deployed as ground-based mobile platforms in production and manufacturing or in logistics \cite{statista2026industrialrobotics}.
Although other types of robots, such as flying, underwater, micro/nano, or soft robots, are used to some extent in industrial settings, they are not directly marketed by established manufacturers of industrial robots \cite{siciliano2016springerHandbook,statistaLeadingRobotCompanies}.
Among industrial MRs, the most common terms are MR, AGV, and AMR.
The definitions and associated functions are discussed, for example, in several publications~\cite{franke2026automated,FRAGAPANE2021405,jahn2020taxonomy}. 
A key consideration is that this distinction cannot be inferred from a single sensor, navigation technology, or hardware component.
The individual robot must further be distinguished from the system in which it operates.
According to the guideline VDI\,2510, an AGV System (AGVS) comprises not only the vehicles but also the guidance control system, equipment for localization and position sensing, data transmission, and infrastructure and peripheral installations~\cite{vdi2510part1}.
Generalizing this view beyond AGVS, an MR system (MRS) comprises one or more MRs together with the control, communication, and supporting elements required for their operation \cite{taranta2021autonomous}. 
Most deployments rely on a fleet controller or fleet manager that assigns orders, coordinates routes and traffic, resolves conflicts, manages charging, and monitors robot states \cite{franke2023identification}. The robot and the deployed MRS are therefore distinct, although functionally interdependent. 
This distinction is captured by the locus of control. 
The decision-making and control functions underlying an action or capability may reside onboard the robot, in a centralized fleet or orchestrating system, or be distributed between both. 
Although AGVs are commonly associated with centralized routing and dispatching and AMRs with decentralized decision-making~\cite{FRAGAPANE2021405}, this relationship is not one-to-one: centrally coordinated fleets may contain robots with substantial onboard autonomy.
The locus of control is therefore treated as a decision-making qualifier for actions and capabilities and therefore influences the classifications as AGV or AMR.
Communication between a robot, the fleet management and the environment enables such distributed functionality. 
VDA\,5050 and other interfaces specify vendor-neutral interfaces for exchanging orders, actions, and status information, thereby supporting heterogeneous fleets and environments \cite{franke2023identification,franke2026m2x}.
Interoperability thus affects how actions and capabilities can be allocated across an MRS.
Industrial MRs can support assembly line work, material handling, logistics and delivery, security surveillance and other activities \cite{blackberry2025roboticstasks}.
Previous work has already taken into account factors such as warehousing processes, capacity, qualifications, and technical implementation~\cite{GU2007warehouseOperations,PEDERSEN2016robotSkills,jahn2020taxonomy}.

\subsection{External Factors of Mobile Robot Systems}
The deployable configuration and operation of an MRS are not determined by the MR alone.
The physical and process infrastructure comprises the warehouse or production layout, floor conditions and gradients, aisle widths and intersections, traffic and restricted zones, storage and production equipment, as well as handover areas, destinations, buffers, and loading, unloading, and charging stations.
Layout and material flow relationships determine feasible routes, transport distances, station utilization, and process capacity, while transfer points define positioning tolerances and load-interface requirements.
Guidance and localization infrastructure may merely support localization or prescribe route selection and movement execution \cite{GU2007warehouseOperations,sperling2023classified,LIU2023pathplanning}.
Its presence therefore does not by itself distinguish an AGV from an AMR. 
It contributes to the classification only when it constrains the vehicle's movement decisions.

Legal and normative requirements primarily affect safety design, system integration, and operation.
Within the European Union, Regulation (EU)\,2023/1230 generally applies from January 20, 2027, and replaces Directive 2006/42/EC by establishing essential health and safety requirements as well as conformity-assessment obligations for machinery.
Accordingly, every robot placed on the market in the EU must have a CE Declaration of Conformity confirming compliance with the harmonized standards. Responsibility lies primarily with the manufacturer or, in certain circumstances, with the operator~\cite{euMachineryRegulation2023}.
Where an AI system in an MRS is intended as a safety component of machinery, or itself constitutes such a product, and the product requires third-party conformity assessment, Regulation (EU),2024/1689 classifies it as high-risk and imposes additional requirements concerning risk management, documentation, human oversight, accuracy, robustness, and cybersecurity~\cite{euAIAct2024}.
ISO\,12100 provides the general methodology for risk assessment and risk reduction~\cite{iso12100}.
More specifically, ISO~3691-4 defines safety requirements and verification procedures for driverless industrial trucks and their systems, explicitly naming AGVs and AMRs as examples and emphasizing the influence of the operating zone on safe operation~\cite{iso3691part4}.
ISO\,13849-1 and IEC\,62061 complement these requirements by providing methods for designing and validating safety-related control systems based on Performance Levels (PLs) and Safety Integrity Levels (SILs), respectively~\cite{iso13849part1,iec62061}.
Outdoor operation within a controlled industrial site does not itself change this framework, since ISO~3691-4 is not restricted to indoor use. 
However, environmental influences such as weather, changing surface friction, and lighting conditions must be addressed in the risk assessment. 
By contrast, the standard excludes vehicles intended for public zones or operation on public roads, where systems such as sidewalk delivery robots are additionally subject to national road-traffic, vehicle-approval, and insurance requirements~\cite{iso3691part4}.
These requirements influence the selection and validation of safety sensors, control architectures, stopping functions, speed limits, warning devices, and operating-zone layouts.
In addition to these requirements, there are other standards for logistics, which are summarized in an overview provided by ISO \cite{isoLogistics}. 
These include, for example, specifications for packaging (such as ISO\,11683 \cite{iso11683} and ISO\,8317 \cite{iso8317}) or for load carriers (such as ISO\,8611 \cite{iso8611part1}). 
These may also be further expanded upon in European or national standards (such as for the Euro pallet in EN\,13698-1 or in the German standard DIN\,EN\,13698-1 \cite{dinEN13698part1}).

Finally, certifications and standardized ratings document suitability for particular markets and operating environments.
The enclosure protection of components is classified using an IP (Ingress Protection) code according to IEC\,60529~\cite{iec60529}.
Cleanroom suitability of equipment can be assessed according to ISO\,14644-14 \cite{iso14644part14}, whereas ESD (electrostatic discharge) suitability must be evaluated within an ESD control program as specified by IEC\,61340-5-1~\cite{iec61340part5part1}.
Temperature ranges, corrosion resistance, and indoor or outdoor suitability provide further application-specific qualifications.
These factors can affect the feasible applications, hardware implementation, and allocation of functions within an MRS, but do not independently establish whether a robot is classified as an MR, AGV, or AMR.

\subsection{Existing Taxonomies and Classification Approaches}
The literature on MRs, AMRs and AGVs is structured according to markedly different viewpoints and abstraction levels. 
Robotics literature organizes the field around locomotion, perception, localization, planning, and control~\cite{siciliano2016springerHandbook,siegwart2011introduction}. 
Process-oriented reviews instead classify warehouse operations such as receiving, storage, order picking, and shipping~\cite{GU2007warehouseOperations}, whereas skill-oriented approaches describe reusable robot abilities for manufacturing tasks~\cite{PEDERSEN2016robotSkills,bogh2012doesyourrobothasskills}. 
Related work on humanoid robots and cobots emphasizes embodiment and physical human--robot cooperation rather than the classification of robots~\cite{Saeedvand_Jafari_Aghdasi_Baltes_2019,peshkin1999cobots}.

More focused surveys examine individual technical or application-specific perspectives. 
These include navigation, localization, SLAM, and path planning~\cite{aizat2023navigationApproaches,saeid2025reviewAutonomousNavigation,LIU2023pathplanning,ullah2024mobileRobotLocalization,waga2025survey,hanenko2025slam,alexander2025comprehensive}, sensing technologies~\cite{liu2024review,andreasson2022sensors}, locomotion, wheel arrangements, and hybrid or soft robot designs~\cite{bruzzone2012locomotion,robotics9020032,tagliavini2022wheeled,taheri2020omnidirectional,sun2021soft,pinskier2022softRobotDesign}, and energy supply and storage~\cite{mikolajczyk2023energy,farooq2023powerSolutions,liang2023next}.
Other reviews focus on warehouse robots, load-carrying robots, and mobile manipulators~\cite{lackner2024review,leong2024exploring,contreras2025mini,gros2023unlocking}, reliability and safety~\cite{dhillon2002robot,papa2018safetyConcepts,markis2019safetyMobileRobotSystems}, or edge AI, networked tasks, and robot collaboration~\cite{RAMASUBRAMANIAN20221083,huang2019mobile,menebroker2025mobile}. 
These publications provide detailed categories for individual perspectives, but do not attempt to classify an MR, AMR or AGV consistently from its intended application to its physical implementation.

Several publications explicitly propose taxonomies, although their units of classification differ. 
Martinez-Gomez et al.\ classify vision systems for ground MRs according to their purpose, components, configuration, and operating context~\cite{martinez2014taxonomy}. 
Russo and Ceccarelli classify mechanical solutions for hybrid MR locomotion, with a focus on flying robots~\cite{robotics9020032}, while García-Cáceres et al.\ classify methods for selecting material-handling equipment rather than the internal properties of the equipment itself~\cite{Taxonomy_MHequipment}. 
At a broader level, Linjawi and Moore relate robot features to technical and operational capabilities~\cite{linjawi2018towards}. 
Jahn et al.\ organize MRs into types, applications, capabilities, and implementations~\cite{jahn2020taxonomy}, whereas Isaka proposes general identifiers based on autonomy, body, communication, domain, environment, and function~\cite{isaka2025taxonomic}.

Approaches more closely related to MRs, AMRs and AGVs primarily emphasize control or autonomy. 
Peters et al.\ classify AGV control systems through guidepath determination, vehicle capacity, and vehicle addressing~\cite{peters1996control}. 
Bostelman and Messina define capability and autonomy levels for automatic, automated, and autonomous unmanned ground vehicles~\cite{bostelman2019augv}, while R{\o}dseth and Vagia characterize AMRs in terms of the presence of autonomy or automation and factors such as human attendance, mission functions, environmental complexity, and cognition~\cite{rodseth2020taxonomy}. 
Fottner et al.\ combine warehousing task levels with stages of automation~\cite{fottner2021autonomous}, and Kr{\"a} et al.\ derive autonomy levels from robot-system tasks, required skills, and the allocation of responsibility between the vehicle and external systems~\cite{kra2022levels}.
Going beyond the brief or feature-based definitions used in much of the literature, Franke et al.\ systematically synthesizes publications to derive evidence-informed definitions of MR, AGV, and AMR and an autonomy-maturity spectrum, thereby providing a terminological and autonomy-oriented basis rather than a taxonomy~\cite{franke2026automated}.
Pereira et al.~\cite{pereira2022towards} propose a taxonomy for food-service robots in which operations such as cooking are decomposed into corresponding tasks and actions, which are further related to the motion primitives a robot must perform.
Table~\ref{tab:taxonomy-comparision} compares the approaches that provide an explicit taxonomy or classification framework.
Since many identified references group abilities such as locomotion and perception into the same category as navigation, we will distinguish here between abilities and robot actions. 
Navigation, for example, includes the robot’s locomotion and perception. 
However, perception and locomotion can also exist separately in a robot without navigation.

\begin{table*}[t]
\caption{Comparison of existing classification approaches. X: explicitly and substantially covered; (X): partially, indirectly, or illustrated without systematic validation; --: not covered.}
\label{tab:taxonomy-comparision}
\centering
\begingroup
\newcommand{\tophead}[1]{%
  \begin{tabular}[t]{@{}c@{}}#1\end{tabular}%
}
\setlength{\tabcolsep}{2.7pt}
\renewcommand{\arraystretch}{1.10}
\resizebox{\textwidth}{!}{%
\begin{tabular}{l*{8}{c}}
\hline
\noalign{\vskip 2pt}
\tophead{Reference}
& \tophead{Industrial\\application}
& \tophead{Operational\\tasks}
& \tophead{Robot\\actions}
& \tophead{Capabilities}
& \tophead{Hardware}
& \tophead{MR/AGV/AMR\\criteria}
& \tophead{Use case\\validation}
& \tophead{Independent\\raters}
\\[1pt]
\hline
Jahn et al.~\cite{jahn2020taxonomy} & (X) & -- & X & X & -- & -- & -- & -- \\
Franke et al.~\cite{franke2026automated} & (X) & -- & -- & (X) & -- & X & -- & -- \\
Russo and Ceccarelli~\cite{robotics9020032} & -- & -- & (X) & (X) & X & -- & X & -- \\
Martinez-Gomez et al.~\cite{martinez2014taxonomy}& (X) & -- & (X) & X & X & -- & X & -- \\
Garc\'ia-C\'aceres et al.~\cite{Taxonomy_MHequipment} & -- & (X) & -- & -- & (X) & -- & -- & -- \\
Linjawi and Moore~\cite{linjawi2018towards} & -- & (X) & X & X & X & -- & X & -- \\
Isaka~\cite{isaka2025taxonomic} & X & -- & (X) & (X) & (X) & -- & X & -- \\
Peters et al.~\cite{peters1996control} & -- & (X) & (X) & -- & (X) & (X) & X & -- \\
Bostelman and Messina~\cite{bostelman2019augv} & -- & -- & X & X & -- & (X) & -- & -- \\
R{\o}dseth and Vagia~\cite{rodseth2020taxonomy} & -- & -- & (X) & (X) & -- & (X) & X & -- \\
Fottner et al.~\cite{fottner2021autonomous} & X & X & (X) & (X) & X & -- & X & -- \\
Kr{\"a} et al.~\cite{kra2022levels} & -- & (X) & X & X & -- & -- & -- & -- \\
Pereira et al.~\cite{pereira2022towards} & -- & (X) & (X) & (X) & (X) & -- & X & -- \\
\hline
\textbf{Our contribution} & X & X & X & X & X & X & X & X \\
\hline
\end{tabular}%
}
\endgroup
\end{table*}

The comparison reveals different forms of evaluation. Existing frameworks are commonly illustrated by example classifications performed by their authors or refined through expert interviews. 
Consequently, none of the identified approaches provides an integrated and explicitly linked classification from industrial applications through operational tasks and robot actions to capabilities and robot hardware, while simultaneously operationalizing the technical distinction between MR, AGV, and AMR and evaluating classification consistency through multiple independent users applying the taxonomy to the same real robots. 
This constitutes the research gap addressed by the present work.

\section{Method} \label{sec:method}
This study treats the taxonomy as a design science research artifact and follows the ETDP~\cite{kundisch2022update}, which extends the taxonomy development method of~\cite{nickerson2013method}. 
The ETDP was selected because it provides a systematic and iterative procedure that explicitly connects taxonomy development with demonstration and evaluation. 
It defines a systematic development process but, as a domain-independent framework, does not prescribe a universally suitable structure for the resulting taxonomy.
The proposed approach expands upon that by drawing on practical experience and the literature to form interconnected layers that can serve as a practical approach for others.
This section reports the first three ETDP phases: problem identification and motivation (ETDP Steps 1--3), definition of the solution objectives (ETDP Steps 4--5), and design and development (ETDP Steps 6--10). 
Section~\ref{sec:taxonomy} demonstrates the resulting comprehensive taxonomy and explains its formal rationale. 
This corresponds to ETDP steps 11--12, during which the taxonomy was refined several times through expert interviews until the ending conditions were met, with the final result presented here.
Section~\ref{sec:evaluation} reports the ex-ante and ex-post evaluation corresponding to Steps 13--17. Communication, the final ETDP phase, is realized through the definitions, visualizations, mapping tables, and classification procedure reported throughout this contribution.

\subsection{Problem Identification and Motivation}
The observed phenomenon comprises MRs used in industrial operations. 
Although such robots have been established for decades, their technological diversity remains insufficiently structured. 
Similar robots are described using different terms, while technically distinct robots may be assigned the same term. 
Differences between scientific disciplines, manufacturer terminology, and translations between languages further reinforce these inconsistencies. 
Existing taxonomies provide valuable partial structures but remain limited in number, cover only selected aspects, or combine applications, functions, capabilities, navigation principles, and technical components at the same abstraction level, as discussed in Section~\ref{sec:literature}.

The scope comprises MRs employed in industrial applications, such as production and manufacturing as well as logistics and warehousing, including cross-domain sorting, sequencing, inspection, and quality-assessment tasks. 
These fields reflect the main industrial contexts identified in market and industry data~\cite{statista2026industrialrobotics,blackberry2025roboticsindustries,blackberry2025roboticsdeployment}.
Professional cleaning and other service tasks are outside the defined process scope, even when performed at a commercial or industrial site.

\begin{figure}[htbp]
    \centering
    \includegraphics[width=\linewidth]{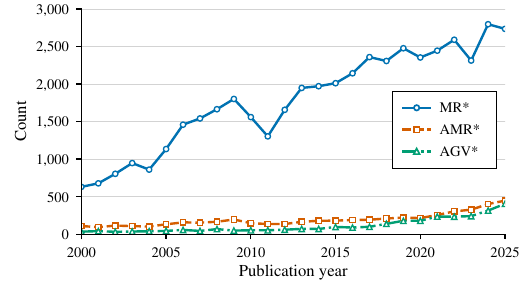}
    \caption{Frequency of the terms ``Mobile Robot*,'' ``Autonomous Mobile Robot*,'' and ``Automated Guided Vehicle*'' as topics in Web of Science.}
    \label{fig:term_frequency}
\end{figure}

MR, AGV, and AMR are selected as the focal terms because they recur across the standards, scientific literature, and industrial product descriptions. 
Their use in research is additionally documented by the topic-frequency analysis from Web of Science in Fig.~\ref{fig:term_frequency}. 

Other terms like ``industrial trucks'' are excluded because they predominantly include manually operated vehicles \cite{iso5053-1_2020}.
A mobile manipulator is not treated as a fourth, mutually exclusive robot type because it describes a physical configuration which is a mobile platform equipped with a manipulator rather than a distinct navigation or autonomy concept and, in addition, is not part of standards and regulations. 
In addition, the expression is not part of standards or norms \cite{10.3389/frobt.2026.1837981}.
Such systems can therefore be included and classified as MR, AGV, or AMR. 
Unmanned Ground Vehicles (UGVs) are excluded since they are used primarily in military outdoor applications \cite{national2003technology}.
Flying robots are commonly referred to as unmanned aerial vehicles (UAVs), which are not covered here because there are currently few commercial solutions and no widespread use of this technology \cite{stocker2017review}. 
Likewise, the broader term autonomous vehicle primarily belongs to the road-vehicle domain~\cite{iso37168_2022,iso22133_2026}.
Nevertheless, the taxonomy is designed to be expandable so that new technologies can be added if necessary or if required by other sectors.

The intended users are researchers and industrial practitioners, including developers and manufacturers, system integrators and planners, and companies selecting or operating MRS. As the relevant constructs are largely established but their relationships remain fragmented, the primary purpose is to structure the phenomenon. The taxonomy is intended to provide a common vocabulary, facilitate the description and comparison of robots, clarify which type of robot is investigated in research, and support the requirement-based identification of suitable robot configurations.

\subsection{Define Objectives of the Solution}
The meta-characteristic defines the perspective from which the phenomenon is structured. For this taxonomy, it is specified as: The task- and system-relevant characteristics of industrial MRs that connect their intended applications to their physical implementation.

This formulation does not require every robot to possess the same characteristics. Instead, it restricts the taxonomy to properties that contribute to describing, differentiating, or classifying industrial MRs across the five abstraction levels.

The following objective ending conditions proposed by~\cite{nickerson2013method} were selected:

\begin{itemize}
    \item No object was merged with or split into multiple objects in the final iteration.
    \item At least one object was classified under every characteristic of every dimension.
    \item No new dimensions or characteristics were added in the final iteration.
    \item No dimensions or characteristics were merged or split in the final iteration.
    \item No dimensions or characteristics were relocated in the final iteration.
    \item Every dimension and every characteristic within a dimension was unique.
\end{itemize}

The following subjective ending conditions were assessed after each iteration:

\begin{itemize}
    \item conciseness,
    \item robustness,
    \item comprehensiveness,
    \item extendibility, and
    \item explanatory power.
\end{itemize}

Several dimensions are intentionally non-exclusive because a robot may perform multiple tasks, possess several capabilities, or contain different hardware components. 
Consequently, semantic uniqueness and explicit assignment rules are required, whereas one-and-only-one assignment is not imposed on these dimensions.

The taxonomy is intended to improve the description, identification, classification, and analysis of individual robots and to support the grouping of systems with similar profiles. 
The evaluation in Section\,\ref{sec:evaluation} focuses on applicability and classification consistency. Requirement-based product identification and large-scale clustering represent further evaluation opportunities.

\subsection{Design and Development}
Following the conceptual-engineering perspective, taxonomy development began with a conceptual-to-empirical iteration. 
The literature, relevant standards, and the conceptual clarification of MR, AGV, and AMR presented in Section~\ref{sec:literature} were used to derive an initial set of dimensions and characteristics. 
Before their application to empirical material, these constructs were assigned to five connected abstraction levels: industrial applications, operational tasks, robot actions, capabilities, and hardware.
The arrangement of these levels was inspired by the separation-of-concerns principle of the Open Systems Interconnection Basic Reference Model~\cite{ISO7498_1}. 
This does not imply a direct correspondence with the seven OSI layers. Rather, the taxonomy adopts its underlying architectural principle of separating distinct but connected levels and explicitly mapping the relationships between adjacent levels. 
Industrial applications describe the deployment context and purpose, operational tasks describe the process steps to be performed, robot actions describe the required behavior, capabilities specify what the system must be able to do, and hardware specifies how these capabilities are physically realized.
This separation prevents characteristics with different meanings and levels of granularity from being treated as equivalent or competing categories.

To complement the conceptual foundation with an application-oriented industrial perspective, a structured screening of official manufacturer websites and available application and product materials was conducted. 
The investigated companies and brands were selected by combining three market overviews covering leading robotics companies by market capitalization, key players in industrial robotics, and major industrial robot manufacturers by revenue~\cite{statistaLeadingRobotCompanies,statistaIndustrialRoboticsKeyPlayers,statistaIndustrialRobotManufacturers}. 
Twenty-three companies were screened: ABB, FANUC, Kawasaki, Epson, Yaskawa, KUKA, DENSO, Universal Robots, Comau, Symbotic, STILL (KION Group), Dematic (KION Group), Linde Material Handling (KION Group), Beijing Roborock Technology, UBTECH Robotics, THK Co., Estun Automation, ATS Automation, PROCEPT BioRobotics, Exail Technologies, Mitsubishi Electric, OMRON, and Dürr AG.
As the underlying sources apply different market indicators, this corpus was not interpreted as a ranking or statistically representative sample.

The screening was application-oriented and was deliberately not restricted to products marketed as MR, AGV, or AMR. 
Such a restriction would reproduce the inconsistent terminology that the taxonomy is intended to overcome. 
At the application and task levels, the broader industrial robotics portfolios were therefore considered to capture the industrial process space in which MRS may operate. 
At the lower levels, only actions, capabilities, and hardware characteristics relevant to robot implementations were retained. 
Content outside the industrial scope defined in this study was excluded.

All relevant descriptions identified during the screening were recorded and assigned to the preliminary abstraction levels, with particular emphasis on applications, operational tasks, and capabilities. 
Manufacturer information was used to establish industrial relevance and practical breadth, whereas the scientific literature and standards reviewed in Section~\ref{sec:literature} were used to define category boundaries and resolve ambiguous terminology.
Explicit mappings between adjacent abstraction levels were subsequently developed to examine how applications relate to tasks, actions to capabilities, and capabilities to their hardware.

\begin{figure}[hptb]
    \centering
    \includegraphics[width=\linewidth]{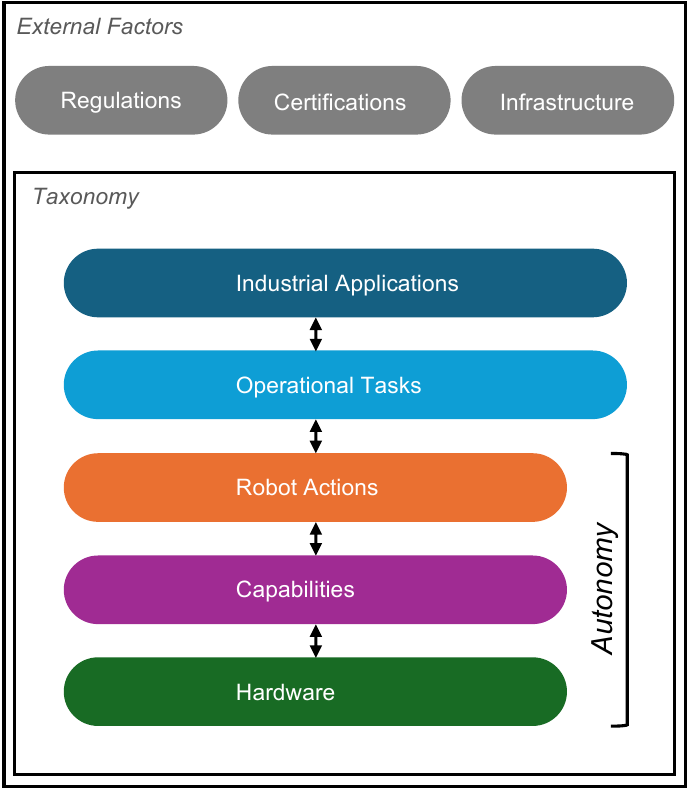}
    \caption{Overview of the proposed taxonomy for classifying mobile robots (MRs), automated guided vehicles (AGVs), and autonomous mobile robots (AMRs) within their working system, which takes into account external factors and multi-criteria features such as autonomy.}
    \label{fig:taxonomy-short}
\end{figure}

The analysis also identified industrial tasks for which no implementation by an MR, AGV or AMR was found in the reviewed material. 
These tasks were retained as potential coverage gaps rather than excluded from the taxonomy. 
This application-driven completeness enables the taxonomy not only to classify existing systems but also to indicate robot actions, capabilities, and hardware that may be required for future solutions. 
It covers production and manufacturing as well as logistics and warehousing applications, since these are the main areas of industrial application \cite{statista2026industrialrobotics}. 
External factors that influence the system where the robots operate, such as infrastructure, regulations, and certifications that influence the taxonomy or the robot's characteristics, are also taken into account.
By linking the intended application, operational tasks, robot actions and capabilities to the hardware used, the taxonomy supports both the classification of existing robots and the identification of a suitable robot class for specific industrial requirements.
An overview of the taxonomy can be found in Fig. \ref{fig:taxonomy-short}.
The resulting mappings between different levels are presented in Section~\ref{sec:taxonomy}, while the identified gaps are discussed in Section~\ref{sec:discussion}.

\section{Taxonomy} \label{sec:taxonomy} 
\begin{figure*}
    \centering
    \includegraphics[width=\textwidth]{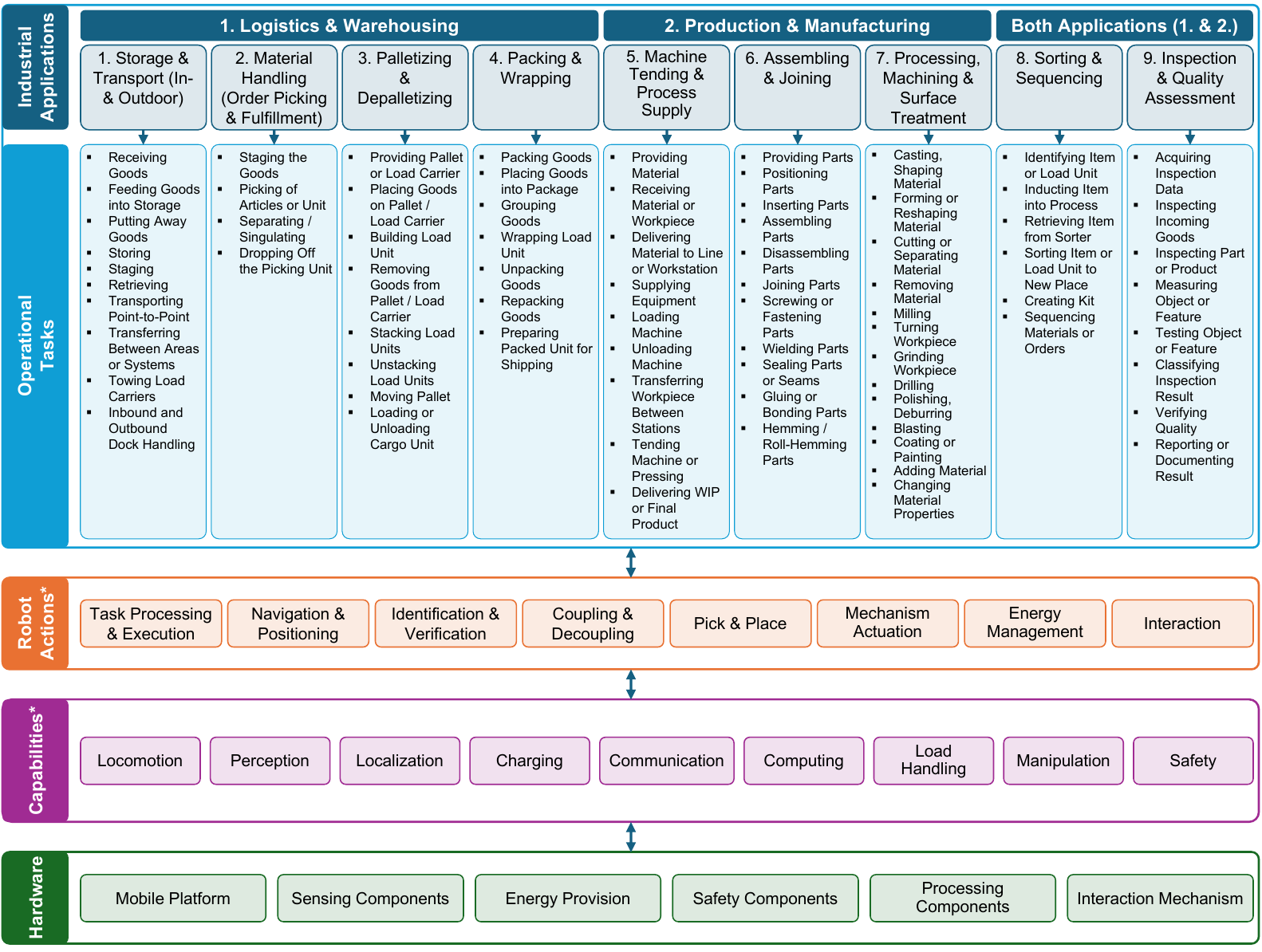}
    \caption{Detailed taxonomy from industrial applications to hardware with an exhaustive list of operational tasks. * The locus of control for capabilities and robot actions may be onboard the robot (decentralized), within a fleet management system (centralized), or distributed across both (hybrid).}
    \label{fig:taxonomy-overview}
\end{figure*}

Analogous to the architectural logic of the OSI Basic Reference Model~\cite{ISO7498_1}, characteristics with a common meaning and level of abstraction are grouped within one layer, while each lower layer describes how elements of the layer above can be realized. 
The taxonomy does not reproduce the seven OSI layers but defines five domain-specific levels: \emph{industrial applications}, \emph{operational tasks}, \emph{robot actions}, \emph{capabilities}, and \emph{hardware}. 
These levels are adapted from a taxonomy for service robots and respectively describe where and for what purpose a robot is used, which process steps it performs, what it must do, what it must be able to do, and which physical components provide these abilities \cite{pereira2022towards}. 
Relationships between adjacent levels are many-to-many rather than one-to-one. 
Infrastructure, regulations, and certifications are treated as external conditions that may constrain these relationships without forming additional taxonomy levels. 
The compact structure is introduced in Fig.~\ref{fig:taxonomy-short}, while an exhaustive overview is provided in Fig.~\ref{fig:taxonomy-overview}.

The taxonomy is completed by the hardware structure in Fig.~\ref{fig:taxonomy-hardware} and the corresponding mapping tables discussed throughout this section.

The terminological basis is provided by the harmonized definitions of MR, AGV, and AMR proposed in~\cite{franke2026automated}. 
Accordingly, an MR constitutes the overarching structural category: 
\begin{quote}
A Mobile Robot (MR) is based on a mobile platform that is capable of locomotion within its environment.
It includes the components required for movement and a chassis. 
The term itself does not prescribe a specific level of autonomy, a specific navigation principle, or a specific control architecture.
Instead, the autonomy and operational behavior of an MR depend on its technical configuration and its integration into a broader system.
When equipped with sensors, computing units, load handling devices, manipulators, or other functional modules an MR can be interpreted as functional specialization such as an AGV or AMR \cite{franke2026automated}.
\end{quote}

Whereas AMRs and AGVs form a specialization of an MR:
\begin{quote}
An Autonomous Mobile Robot (AMR) is a functional specialization of an MR that is characterized by onboard sensing, computing, and software capabilities enabling autonomous behavior within a defined operational environment.
An AMR is equipped with manipulators or other functional modules as well as advanced sensing and computing technologies. 
It is able, at least to a certain extent, to navigate freely on different paths and to localize itself within its environment. 
Furthermore, an AMR is capable of real-time decentralized decision-making and can act either as an individual participant or as part of a system with other MRs or third-party entities. 
It can also adapt to infrastructure changes and avoid obstacles, depending on its technical configuration and operational environment.
Thus, an AMR is not defined solely by its hardware, but also by software-enabled autonomy \cite{franke2026automated}.
\end{quote}

\begin{quote}
An Automated Guided Vehicle (AGV) is a restricted functional specialization of an MR designed primarily for material transport tasks in industrial or warehouse environments.
An AGV is equipped with a mobile chassis and load handling capability and operates along predefined paths, routes, trajectories, or corridors.
These movement constraints may be derived from physical guidance infrastructure, such as markers, magnetic tracks, or optical lines, or from virtual guidance structures and externally assigned routes.
In multi-vehicle deployments, AGVs are often coordinated by a central control system, fleet manager, or similar supervisory instance, in which case the overall configuration can be described as an AGV system (AGVS).
In its simplest form, an AGV follows a predefined path and executes actions such as stopping or load transfer based on externally defined triggers.
However, the defining characteristic remains that the vehicle's movement and task execution are primarily constrained by predefined guidance or system-level control rather than by fully decentralized, perception-based navigation \cite{franke2026automated}.
\end{quote}

However, the categories and attributes of the taxonomy are not inspired by the referenced definitions but are derived from practical and theoretical evidence. 
The definitions serve here as proposal for the classification of the terms MR, AMR, and AGV and can be replaced, adapted, or expanded for other purposes.

\subsection{Industrial Applications and Operational Tasks}
Industrial applications form the highest level and define the purpose and context of deployment. 
The taxonomy distinguishes applications in \emph{logistics and warehousing}, \emph{production and manufacturing}, and applications shared by both domains, since industrial robots primarily perform tasks there \cite{statista2026industrialrobotics,statistaTrustedRoboticsTasks}.
Logistics and warehousing applications cover transportation, inventory management, packaging, and material handling \cite{kozlenkova2015role}. 
Production and manufacturing applications follow ISO~15531-1:2004, which describes manufacturing as functions or activities performed on material to transform it from a raw or semifinished state into a state of further completion~\cite{iso15531-1}.
The resulting nine application clusters comprise storage and transport; material handling; palletizing and depalletizing; packing and wrapping; machine tending and process supply; assembling and joining; processing, machining, and surface treatment; sorting and sequencing; and inspection and quality assessment.

Each application is decomposed into operational tasks that describe individual process steps without prescribing their robotic implementation. 
Examples include receiving goods, picking an item, providing material, loading a machine, sorting a load unit, or acquiring inspection data. 
The complete application-to-task structure is shown in Fig.~\ref{fig:taxonomy-overview}. Tables~\ref{tab:tasks-robot-types-logistics}--\ref{tab:tasks-robot-types-both} additionally relate these tasks to MR, AGV, and AMR. 
In these tables, \textit{X} denotes a typical or characteristic fit, \textit{o} a possible or configuration-dependent fit, and \textit{--} a task that is not characteristic of the respective robot type. 
The operational tasks and their assignments result from the procedure described in Section~\ref{sec:method}, based on the clustering of manufacturers' websites and identified literature.

\begin{table}[htbp]
\centering
\caption{Mapping of logistics and warehousing operational tasks \\ to mobile robot types.}
\label{tab:tasks-robot-types-logistics}
\renewcommand{\arraystretch}{1.08}
\setlength{\tabcolsep}{2pt}
\scriptsize
\begin{tabular}{|c|p{0.58\columnwidth}|c|c|c|}
\hline
\textbf{Appl.} 
& \textbf{Operational Task} 
& \textbf{MR} 
& \textbf{AGV} 
& \textbf{AMR} \\
\hline

\multirow{10}{*}{%
\rotatebox[origin=c]{90}{%
\parbox{2.4cm}{\centering Storage \& Transport (In- \& Outdoor)}}}
& Receiving goods & o & X & X \\
& Feeding goods into storage & o & X & X \\
& Putting away goods & o & X & X \\
& Storing & o & X & X \\
& Staging & o & X & X \\
& Retrieving & o & X & X \\
& Transporting point-to-point & o & X & X \\
& Transferring between areas or systems & o & X & X \\
& Towing load carriers & o & X & X \\
& Inbound and outbound dock handling & o & X & X \\
\hline

\multirow{4}{*}{%
\rotatebox[origin=c]{90}{%
\parbox{1.0cm}{\centering Material \\ Handling}}}
& Staging the goods & o & X & X \\
& Picking of articles or units & o & o & X \\
& Separating / singulating & o & - & X \\
& Dropping off the picking unit & o & X & X \\
\hline

\multirow{8}{*}{%
\rotatebox[origin=c]{90}{%
\parbox{2.8cm}{\centering Palletizing \\ \& Depalletizing}}}
& Providing pallet or load carrier & o & X & X \\
& Placing goods on pallet / load carrier & o & - & o \\
& Building load unit & o & - & X \\
& Removing goods from pallet / load carrier & o & - & X \\
& Stacking load units & o & - & X \\
& Unstacking load units & o & - & X \\
& Moving pallet & o & X & X \\
& Loading or unloading cargo unit & o & X & X \\
\hline

\multirow{7}{*}{%
\rotatebox[origin=c]{90}{%
\parbox{2.4cm}{\centering Packing \\ \& Wrapping}}}
& Packing goods & o & - & X \\
& Placing goods into package & o & - & X \\
& Grouping goods & o & - & X \\
& Wrapping load unit & - & - & - \\
& Unpacking goods & o & - & X \\
& Repacking goods & o & - & X \\
& Preparing packed unit for shipping & - & - & - \\
\hline
\end{tabular}
\end{table}

\begin{table}[htbp]
\centering
\caption{Mapping of production and manufacturing operational tasks \\ to mobile robot types.}
\label{tab:tasks-robot-types-production}
\renewcommand{\arraystretch}{1.08}
\setlength{\tabcolsep}{2pt}
\scriptsize

\begin{tabular}{|c|p{0.58\columnwidth}|c|c|c|}
\hline
\textbf{Appl.}
& \textbf{Operational Task} 
& \textbf{MR} 
& \textbf{AGV} 
& \textbf{AMR} \\
\hline

\multirow{9}{*}{%
\rotatebox[origin=c]{90}{%
\parbox{3.2cm}{\centering Machine Tending \\ \& Process Supply}}}
& Providing material & o & X & X \\
& Receiving material or workpiece & o & o & X \\
& Delivering material to line or workstation & o & X & X \\
& Supplying equipment & o & X & X \\
& Loading machine & o & o & o \\
& Unloading machine & o & o & o \\
& Transferring workpiece between stations & o & X & X \\
& Tending machine or pressing & o & - & o \\
& Delivering WIP or final product & o & X & X \\
\hline

\multirow{11}{*}{%
\rotatebox[origin=c]{90}{%
\parbox{2.8cm}{\centering Assembling \\ \& Joining}}}
& Providing parts & o & X & X \\
& Positioning parts & o & - & X \\
& Inserting parts & o & - & o \\
& Assembling parts & - & - & - \\
& Disassembling parts & - & - & - \\
& Joining parts & - & - & - \\
& Screwing or fastening parts & - & - & - \\
& Welding parts & - & - & - \\
& Sealing parts or seams & - & - & - \\
& Gluing or bonding parts & - & - & - \\
& Hemming / roll-hemming parts & - & - & - \\
\hline

\multirow{13}{*}{%
\rotatebox[origin=c]{90}{%
\parbox{3.4cm}{\centering Processing, Machining \\ \& Surface Treatment}}}
& Casting, shaping material & - & - & - \\
& Forming or reshaping material & - & - & - \\
& Cutting or separating material & - & - & - \\
& Removing material & o & - & o \\
& Milling & - & - & - \\
& Turning workpiece & - & - & - \\
& Grinding workpiece & - & - & - \\
& Drilling & - & - & - \\
& Polishing, deburring & - & - & - \\
& Blasting & - & - & - \\
& Coating or painting & - & - & - \\
& Adding material & - & - & - \\
& Changing material properties & - & - & - \\
\hline
\end{tabular}
\end{table}

\begin{table}[htbp]
\centering
\caption{Mapping of cross-domain operational tasks \\ to mobile robot types.}
\label{tab:tasks-robot-types-both}
\renewcommand{\arraystretch}{1.08} \setlength{\tabcolsep}{2pt} \scriptsize
\begin{tabular}{|c|p{0.58\columnwidth}|c|c|c|}
\hline
\textbf{Appl.} & \textbf{Operational Task} & \textbf{MR} & \textbf{AGV} & \textbf{AMR} \\
\hline
\multirow{6}{*}{%
\rotatebox[origin=c]{90}{%
\parbox{1.8cm}{\centering Sorting \& \\ Sequencing}}}
& Identifying item or load unit & o & X & X \\
& Inducting item into process & o & o & X \\
& Retrieving item from sorter & o & o & X \\
& Sorting item or load unit to new place & o & o & X \\
& Creating kit & o & - & X \\
& Sequencing materials or orders & o & o & X \\
\hline

\multirow{8}{*}{%
\rotatebox[origin=c]{90}{%
\parbox{2.2cm}{\centering Inspection \& \\ Quality Assessment}}}
& Acquiring inspection data & o & - & o \\
& Inspecting incoming goods & o & - & o \\
& Inspecting part or product & o & - & o \\
& Measuring object or feature & o & - & o \\
& Testing object or feature & o & - & o \\
& Classifying inspection result & o & - & o \\
& Verifying quality & o & - & o \\
& Reporting or documenting result & o & - & o \\
\hline
\end{tabular}
\end{table}

\subsection{Robot Actions, Capabilities, and Hardware}

The following three levels distinguish between executed robot action, the abilities enabling that behavior, and their physical realization. 
This separation is necessary because they answer different questions: an operational task specifies which process step must be completed, a robot action describes what capabilities the robot needs to complete it, a capability specifies what the system must be able to do, and hardware describes through which physical components this ability is realized. 
Keeping these levels separate prevents behaviors, robot properties, and technical components from being treated as equivalent classification characteristics.

The robot-action level abstracts from domain-specific operational tasks to recurring functional behaviors without prescribing their technical implementation. 
It comprises task processing and execution, navigation and positioning, identification and verification, coupling and decoupling, pick and place, mechanism actuation, energy management, and interaction and collaboration. 
In this taxonomy, the action categories are delimited as follows.
\textit{Task processing and execution} denotes receiving and interpreting an assigned task, initiating and coordinating its action sequence, and monitoring its state and completion. 
\textit{Navigation and positioning} includes obtaining and following a route, whether planned onboard or provided externally, while estimating and controlling the robot's pose relative to its environment and destination. 
\textit{Identification and verification} involves recognizing a relevant item, load unit, location, person, or state and confirming it against task-specific information or criteria. 
\textit{Coupling and decoupling} contains establishing or releasing a temporary physical connection between the robot and a load carrier, station, or other equipment. 
\textit{Pick and place} means the locating, taking up, moving, and releasing an item or load at a target pose using an end effector. 
\textit{Mechanism actuation} denotes coordinated movement of the mobile platform and an integrated (non-) end-effector load-handling mechanism to reposition or transfer a load, for example by driving beneath a load carrier and actuating a lifting platform. 
\textit{Energy management} involves monitoring the robot's energy state and initiating, conducting, and terminating charging or other energy-transfer processes. 
\textit{Interaction} entails perceiving relevant entities, exchanging information, and coordinating behavior with humans, other robots, or infrastructure to perform interdependent activities safely, such as collaboration or cooperation.
For example, providing a load at a workstation may involve navigation and positioning, identification and verification, and mechanism actuation, while coupling and decoupling or pick and place may additionally be required depending on the process design. 
Conversely, navigation and positioning supports operational tasks across multiple applications. 
An operational task may therefore be decomposed into several robot actions, while the same action may be reused across different tasks and application domains. 
The bidirectional relationship in Fig.~\ref{fig:taxonomy-overview} represents this many-to-many relationship.
A universal operational task-to-robot action mapping is deliberately not provided because the robot actions required for the same operational task depend on the process design, robot configuration, supporting infrastructure, and allocation of functions within the overall system. 
At this level of abstraction, many tasks could involve most or all action categories; a fixed mapping would therefore be either non-discriminatory or misleading. 
The relevant robot action set must instead be determined for the individual use case.

Whereas an action describes behavior performed during an execution sequence, a capability represents a robot property that enables this behavior. 
A capability may support several actions and can be available even when it is not invoked in a particular task. 
The taxonomy distinguishes locomotion, perception, localization, charging, communication, computing, load handling, manipulation, and safety, which are defined as follows:
\textit{Locomotion} is the ability to move the mobile platform. 
\textit{Perception} is the ability to acquire and interpret information about the robot and its environment. 
\textit{Localization} is the ability to determine the robot's pose within a reference frame. 
\textit{Charging} is the ability to replenish the robot's energy supply. 
\textit{Communication} is the ability to exchange information with other entities. 
\textit{Computing} is the ability to process data and execute control and decision logic. 
\textit{Load handling} is the ability to receive, support, carry, lift, lower, or transfer loads without necessarily grasping them. 
\textit{Manipulation} is the ability to grasp and deliberately change the pose of an object or load using an end effector. 
\textit{Safety} is the ability to detect hazards and maintain or restore a safe state.
Separating capabilities from actions allows the functional requirements of an action to be specified without preselecting a particular component or technical architecture. 
For example, navigation and positioning require locomotion, perception, localization, communication, and computing. 
Perception, however, also supports identification and verification, pick and place, and collaboration. 
Neither an individual capability nor a particular combination of capabilities is therefore synonymous with a robot action.

Table~\ref{tab:robot-actions-capabilities} formalizes these relationships. 
Here, ``X'' denotes the typical used capability, ``o'' an optional, conditional, or supporting capability, and ``--'' a capability that is not required. 
The mapping expresses the minimum functional dependencies between the two levels while retaining configuration-dependent differences between robots.

\begin{table*}[htbp]
\centering
\caption{Mapping of robot actions to capabilities.}
\label{tab:robot-actions-capabilities}
\renewcommand{\arraystretch}{1.2}
\resizebox{\textwidth}{!}{%
\begin{tabular}{lccccccccc}
\hline
\textbf{Robot Action} 
& \textbf{Locomotion} 
& \textbf{Perception} 
& \textbf{Localization} 
& \textbf{Charging} 
& \textbf{Communication} 
& \textbf{Computing} 
& \textbf{Load Handling} 
& \textbf{Manipulation} 
& \textbf{Safety} \\
\hline
Task processing \& execution & o & o & o & - & X & X & - & - & o \\
Navigation \& positioning & X & X & X & - & X & X & - & - & X \\
Identification \& verification & - & X & - & - & o & X & - & - & o \\
Coupling \& decoupling & X & o & - & - & o & o & - & - & o \\
Pick \& place & o & X & o & - & o & X & X & X & o \\
Mechanism Actuation & X & o & o & - & o & X & X & - & o \\
Energy management & o & o & o & X & o & X & - & - & o \\
Interaction & o & X & o & - & X & X & o & o & X \\
\hline
\end{tabular}}
\end{table*}

The locus of control qualifies robot actions and capabilities but does not constitute a further abstraction level. 
It specifies where the decision-making and control functions underlying an action or capability are located. 
These functions may reside onboard the robot, within a centralized fleet or supervisory system, or be distributed across both, as indicated in Fig.~\ref{fig:taxonomy-overview}.

Hardware forms the lowest level and describes how capabilities are physically realized. 
Its separation from the capability level is required because the same capability may be implemented through alternative component configurations, while one hardware component may contribute to several capabilities. 
For example, localization can be realized through different combinations of sensing and processing components, and the same sensing components may support perception, localization, and safety. 
The presence of a component therefore does not by itself determine a specific capability, action, or application.

\begin{figure*}[b]
    \centering
    \includegraphics[width=\textwidth]{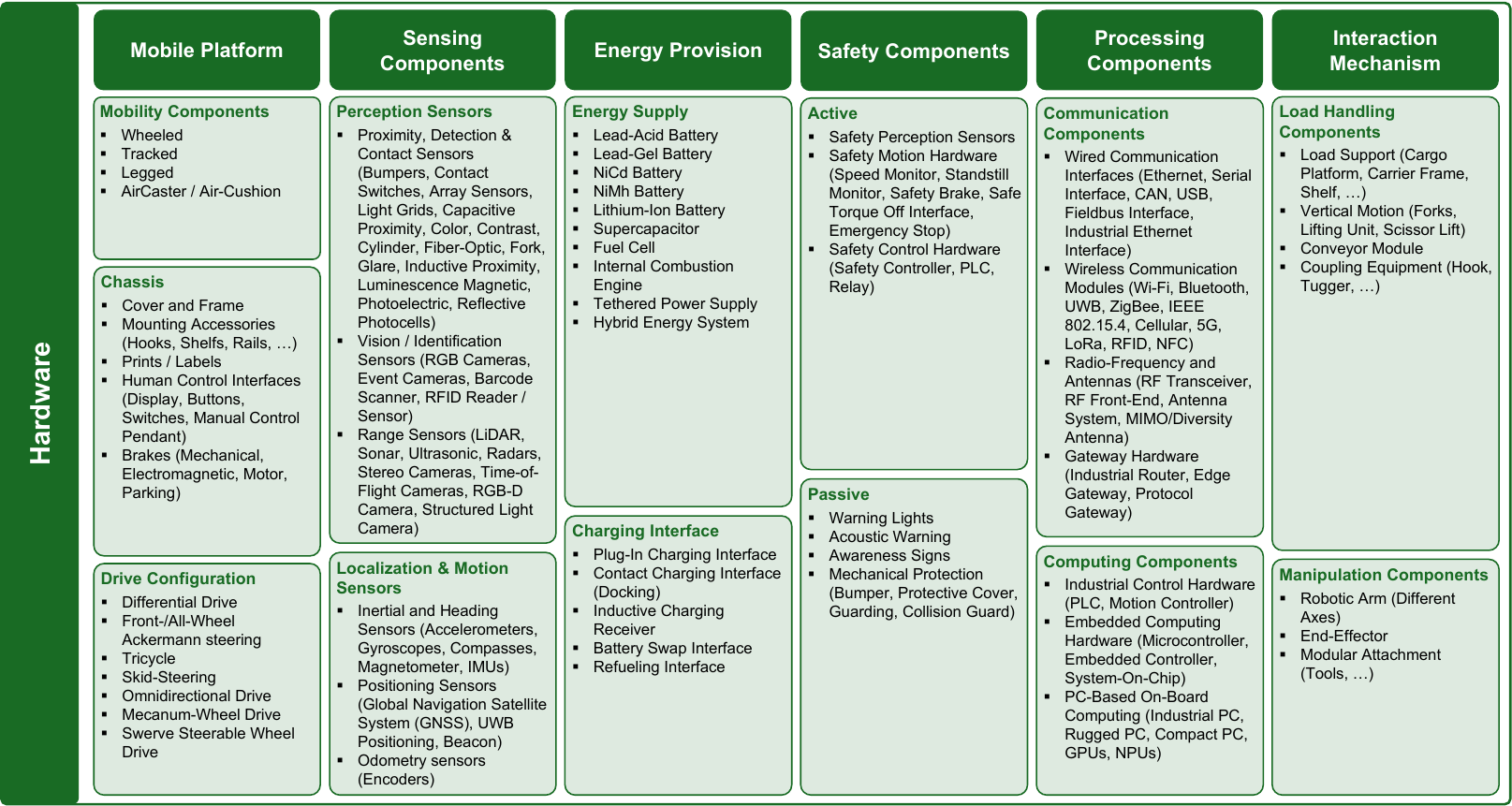}
    \caption{Detailed hardware taxonomy of components used in mobile robots (MRs), automated guided vehicles (AGVs), and autonomous mobile robots (AMRs).}
    \label{fig:taxonomy-hardware}
\end{figure*}

The six hardware groups are the mobile platform, sensing components, energy provision, safety components, processing components, and interaction mechanisms. 
Their attributes include, for example, mobility and drive configurations, perception and localization sensors, energy supplies and charging interfaces, active and passive safety components, communication and computing hardware, and load-handling or manipulation components. 
The complete attribute structure is provided in Fig.~\ref{fig:taxonomy-hardware}. 

Table~\ref{tab:capabilities-hardware} connects the capabilities to the hardware groups required or commonly used for their realization.

\begin{table*}[htbp]
\centering
\caption{Mapping of capabilities to hardware groups.}
\label{tab:capabilities-hardware}
\renewcommand{\arraystretch}{1.2}
\resizebox{\textwidth}{!}{%
\begin{tabular}{lcccccc}
\hline
\textbf{Capability} & \textbf{Mobile Platform} & \textbf{Sensing Components} & \textbf{Energy Provision} & \textbf{Safety Components} & \textbf{Processing Components} & \textbf{Interaction Mechanism} \\
\hline
Locomotion & X & o & X & o & X & - \\
Perception & - & X & X & o & X & - \\
Localization & - & X & X & o & X & - \\
Charging & - & - & X & o & o & - \\
Communication & - & o & X & o & X & - \\
Computing & - & - & X & o & X & - \\
Load Handling & o & o & X & o & X & X \\
Manipulation & o & o & X & o & X & X \\
Safety & - & o & X & X & o & o \\
\hline
\end{tabular}}
\end{table*}

The adjacent-layer mappings are complemented by tables that relate selected taxonomy characteristics to MR, AGV, and AMR. 
Table~\ref{tab:hardware-robot-types} assigns characteristic hardware classes to the three terms without implying that every listed component must be installed. 

\begin{table}[htbp]
\centering
\caption{Mapping of hardware classes to mobile robot types.}
\label{tab:hardware-robot-types}
\renewcommand{\arraystretch}{1.08} \setlength{\tabcolsep}{2pt} \scriptsize
\begin{tabular}{|c|p{0.58\columnwidth}|c|c|c|}
\hline
\textbf{Group} & \textbf{Hardware Class / Component} & \textbf{MR} & \textbf{AGV} & \textbf{AMR} \\
\hline
\multirow{8}{*}{%
\rotatebox[origin=c]{90}{%
\parbox{4.8cm}{\centering Sensing \\ Components}}}
& \textit{Perception Sensors} &  &  &  \\
& Proximity, Detection \& Contact Sensors (Bumpers, Contact Switches, Array Sensors, Light Grids, Capacitive Proximity, Color, Contrast, Cylinder, Fiber-Optic, Fork, Glare, Inductive Proximity, Luminescence, Magnetic, Photoelectric, Reflective Photocells) & o & X & X \\
& Vision / Identification Sensors (RGB Cameras, Event Cameras, Barcode Scanners, RFID Readers / Sensors) & o & o & X \\
& Range Sensors (LiDAR, Sonar, Ultrasonic, Radar, Stereo Cameras, Time-of-Flight Cameras, RGB-D Cameras, Structured-Light Cameras) & o & o & X \\
& \textit{Localization \& Motion Sensors} &  &  &  \\
& Inertial and Heading Sensors (Accelerometers, Gyroscopes, Compasses, Magnetometers, IMUs) & o & X & X \\
& Positioning Sensors (Global Navigation Satellite System (GNSS), UWB Positioning, Beacons) & o & o & o \\
& Odometry Sensors (Encoders) & o & X & X \\
\hline
\multirow{9}{*}{%
\rotatebox[origin=c]{90}{%
\parbox{5.2cm}{\centering Processing \\ Components}}}
& \textit{Communication Components} &  &  &  \\ 
& Wired Communication Interfaces (Ethernet, Serial Interfaces, CAN, USB, Fieldbus Interfaces, Industrial Ethernet Interfaces) & o & X & X \\
& Wireless Communication Modules (Wi-Fi, Bluetooth, UWB, ZigBee, IEEE 802.15.4, Cellular, 5G, LoRa, RFID, NFC) & o & X & X \\ 
& Radio-Frequency and Antenna Hardware (RF Transceivers, RF Front-Ends, Antenna Systems, MIMO / Diversity Antennas) & o & X & X \\ 
& Gateway Hardware (Industrial Routers, Edge Gateways, Protocol Gateways) & o & o & o \\
& \textit{Computing Components} &  &  &  \\
& Industrial Control Hardware (PLCs, Motion Controllers) & o & X & X \\
& Embedded Computing Hardware (Microcontrollers, Embedded Controllers, Systems-on-Chip) & o & X & X \\
& PC-Based On-Board Computing (Industrial PCs, Rugged PCs, Compact PCs, GPUs, NPUs) & o & o & X \\
\hline
\multirow{9}{*}{%
\rotatebox[origin=c]{90}{%
\parbox{3.5cm}{\centering Interaction \\ Mechanism}}}
& \textit{Load Handling Components} &  &  &  \\
& Load Support (Cargo Platforms, Carrier Frames, Shelves, \ldots) & o & X & X \\
& Vertical Motion (Forks, Lifting Units, Scissor Lifts) & o & X & X \\
& Conveyor Modules & o & X & X \\
& Coupling Equipment (Hooks, Tuggers, \ldots) & o & X & X \\
& \textit{Manipulation Components} &  &  &  \\
& Robotic Arms (Different Numbers and Configurations of Axes) & o & - & X \\
& End-Effectors & o & - & X \\
& Modular Attachments (Tools, Interchangeable Functional Modules, \ldots) & o & o & X \\
\hline
\end{tabular}
\end{table}

Table~\ref{tab:navigation-guidance-principles} connects navigation principles with their technical realization, required hardware, infrastructure, and characteristic robot types. 
The presence of markers, QR codes, magnetic elements, reflectors, or other infrastructure is not sufficient for classification by itself. 
It must additionally be determined whether these elements merely support localization or constrain route selection and movement execution.
The mapping refers to the overall guidance principle and its listed technical realizations. 

\begin{table*}[htbp]
\centering
\caption{Mapping of navigation guidance principles, their technical realizations, required hardware and infrastructure, and mobile robot types. Based on \cite{FRAGAPANE2021405}}
\label{tab:navigation-guidance-principles}
\renewcommand{\arraystretch}{1.15}
\setlength{\tabcolsep}{2pt}
\footnotesize
\begin{tabular}{|
>{\raggedright\arraybackslash}p{0.105\textwidth}|
>{\raggedright\arraybackslash}p{0.175\textwidth}|
>{\raggedright\arraybackslash}p{0.235\textwidth}|
>{\raggedright\arraybackslash}p{0.265\textwidth}|
>{\centering\arraybackslash}p{0.035\textwidth}|
>{\centering\arraybackslash}p{0.035\textwidth}|
>{\centering\arraybackslash}p{0.035\textwidth}|}
\hline
\textbf{Guidance Principle} & \textbf{Technical Realization} & \textbf{Required Hardware} & \textbf{Required Infrastructure} & \textbf{MR} & \textbf{AGV} & \textbf{AMR} \\
\hline
Mechanical Guidance (fixed or predefined navigation)
& Rail-, track-, or channel-guided movement
& Mechanical guide rollers or tracking mechanism; optional Proximity, Detection \& Contact Sensors; Embedded Computing Hardware
& Mechanical rail, track, or channel; fixed physical guide path
& o & X & - \\
\hline
Optical Guidance (fixed or predefined navigation)
& Optical line or tape following
& Proximity, Detection \& Contact Sensors, particularly color, contrast, or photoelectric sensors; alternatively downward-facing Vision / Identification Sensors; Embedded Computing Hardware
& Painted, colored, or reflective line or tape; fixed physical guide path
& o & X & - \\
\hline
Inductive Guidance (fixed or predefined navigation)
& Embedded-wire guidance
& Inductive detection sensor or electromagnetic receiver; Embedded Computing Hardware
& Current-carrying wire embedded in the floor; fixed physical guide path
& o & X & - \\
\hline
Cartesian Reference (fixed or predefined navigation)
& Optically encoded reference points using QR codes, barcodes, or other markers; magnetically encoded reference points; radio- or UWB-beacon-based positioning
& Vision / Identification Sensors; Odometry Sensors; magnetic or inductive detection sensors; Positioning Sensors; Wireless Communication Modules; Radio-Frequency and Antenna Hardware; Embedded or PC-Based On-Board Computing
& Distributed floor, wall, or magnetic markers or beacons with known Cartesian coordinates; discrete reference points
& o & X & o \\
\hline
Inertial Guidance (fixed or predefined navigation)
& Dead reckoning based on distance and heading measurements, optionally corrected at reference points
& Odometry Sensors; Inertial and Heading Sensors; Embedded Computing Hardware
& No continuous physical guide path; optional reference markers for drift correction; typically predefined virtual routes
& o & X & o \\
\hline
Laser Guidance (predefined or free navigation)
& Reflector-based localization; natural-feature laser localization; LiDAR-based simultaneous localization and mapping
& Range Sensors, particularly LiDAR or laser scanners; Odometry Sensors; Embedded or PC-Based On-Board Computing
& Retroreflectors with known positions, usually combined with predefined virtual routes; prior environment map or natural environmental features; alternatively no dedicated guidance infrastructure and free navigation within defined travel areas
& o & X & X \\
\hline
Vision-Based Guidance (predefined or free navigation)
& Visual odometry; natural-feature visual localization; visual simultaneous localization and mapping
& Vision / Identification Sensors; optional Odometry Sensors; optional Inertial and Heading Sensors; PC-Based On-Board Computing
& No dedicated guidance infrastructure; relative pose estimation based on image sequences; prior visual map or recognizable environmental features; predefined or adaptable routes
& o & o & X \\
\hline
\end{tabular}
\end{table*}

Finally, Table~\ref{tab:autonomy-levels-robot-types} relates the autonomy maturity levels from~\cite{franke2026automated} to MR, AGV, and AMR. 
Together with the locus of control, this mapping distinguishes predefined or system-constrained execution from increasingly onboard and perception-based autonomous behavior. 
The resulting layered profile can be read top-down to derive actions, capabilities, and hardware from an intended application or bottom-up to describe an existing robot. 
The final assignment to MR, AGV, or AMR follows the defining criteria rather than the number of matching characteristics.

\begin{table}[htbp]
\centering
\caption{Mapping of autonomy maturity levels to mobile robot types from \cite{franke2026automated}.}
\label{tab:autonomy-levels-robot-types}
\renewcommand{\arraystretch}{1.10}
\setlength{\tabcolsep}{1.5pt}
\scriptsize
\begin{tabular}{|
>{\raggedright\arraybackslash}p{0.20\columnwidth}|
>{\raggedright\arraybackslash}p{0.52\columnwidth}|
>{\centering\arraybackslash}p{0.055\columnwidth}|
>{\centering\arraybackslash}p{0.055\columnwidth}|
>{\centering\arraybackslash}p{0.055\columnwidth}|}
\hline
\textbf{Autonomy Level} & \textbf{Characteristics} & \textbf{MR} & \textbf{AGV} & \textbf{AMR} \\
\hline
Zero Autonomy & Remote control; Locomotion & X & - & - \\
\hline
Safe and Simple Purpose Fulfillment & Safe locomotion and safe fulfillment of purpose; Obstacle avoidance in a static environment & X & X & o \\
\hline
Orientation and Interaction & Handling of load units; Independent navigation, localization, and mapping & X & X & X \\
\hline
Context Awareness & Handling of unseen items; Context-appropriate object detection in a dynamic environment & X & o & X \\
\hline
Adaption and Decision-Making & Learning and adaption; Interoperability, communication, and negotiation with third-party participants & X & - & X \\
\hline
Independence & Plug-and-play use; Ethical behavior according to norms and values with humans in context & X & - & X \\
\hline
\end{tabular}
\end{table}

\section{Evaluation} \label{sec:evaluation}
The evaluation implements ETDP Steps 13--17 and comprises two complementary stages. 
First, real-world use-cases from different manufacturers are examined whether the taxonomy can represent heterogeneous real-world robots and produce traceable classifications across its abstraction levels. 
Second, an independent rater study examines whether the raters can apply the taxonomy consistently to the same product descriptions. 
The evaluation therefore assesses the applicability, interpretability, and classification consistency of the taxonomy. 
It does not assess the technical performance of the selected robots.

Nine commercially available robots from eight manufacturers were purposively selected from official data sheets.
The cases were chosen to cover different combinations of robot types.
The sample was balanced across the three reference classes and comprised three MRs, three AGVs, and three AMRs. 
The selection was intended to provide heterogeneous and potentially ambiguous classification situations rather than a statistically representative sample of the market.
The case descriptions are the original data sheets of the manufacturers.

\subsection{Real-World Use Cases}
The following use cases provide a concise summary of how manufacturers describe and classify the robots, how they are categorized in the taxonomy, and where ambiguities arise due to the manufacturers' descriptions.

\textit{Case 1: AgileX Ranger Mini 3 (MR) \cite{agilexRangerMini3}.}
The omnidirectional platform is explicitly intended for industrial deployment, but the description does not specify a concrete application cluster or operational task beyond carrying a payload. 
It primarily documents locomotion, energy provision, communication interfaces, and a modular mobile platform. 
Sensors, localization, task processing, a navigation principle, and a locus of control are not sufficiently described. 
The platform can therefore be represented at the hardware and capability levels, but the available evidence does not support classification as either an AGV or an AMR. It was retained as an MR.

\textit{Case 2: Neobotix MP-400 (MR) \cite{neobotixMP400}.}
The platform is intended primarily for flexible material transport and thus represents \emph{Storage \& Transport}, particularly point-to-point movement of materials. 
Its description provides evidence for locomotion, computing and communication through its software and ROS~2 support, payload carrying, and optional perception sensors. 
A robot arm and other functional equipment are described as possible configurations but are not installed components of the base robot. 
The description does not sufficiently specify its guidance principle, localization method, locus of control, or decentralized navigation behavior. 
Consequently, the available information supports the general MR criteria but the robot can be extended to a robot with characteristics of an AMR, when equipped with functional modules and the corresponding software for acting autonomously.

\textit{Case 3: Eddyfi VersaTrax VT-P320 (MR) \cite{eddyfiVersaTraxPSeries}.}
The tethered crawler represents \emph{Inspection \& Quality Assessment}. 
Its operational tasks include acquiring, recording, and documenting visual inspection data in pipelines, tunnels, and other difficult-to-access industrial environments. 
Navigation and positioning as well as identification and verification are performed through remote operator control. 
The corresponding capabilities and hardware comprise tracked locomotion, cameras and lighting for perception, a tethered communication connection, external control and processing equipment, and a mobile platform designed for harsh environments. 
Because the robot is remotely operated, does not perform autonomous navigation, and is not designed primarily for material transport, it represents the \emph{Zero Autonomy} level and was reference-classified as an MR.

\textit{Case 4: GEBHARDT KARIS Light (AGV) \cite{gebhardtKarisLight}.}
This robot represents \emph{Storage \& Transport} within a static loop. 
Its operational sequence consists of collecting goods at one station, transporting them along the loop, and delivering them to another station. 
The documented actions primarily comprise task processing, navigation and positioning, and configuration-dependent load transfer or mechanism actuation. 
The modular mobile platform, landmark-based localization, LiDAR-based safety, and configurable top module provide locomotion, localization, load handling, computing, and safety capabilities. 
Because the robot follows a predefined, track- and landmark-guided loop and no decentralized free-navigation behavior is described, it was reference-classified as an AGV.

\textit{Case 5: Jungheinrich EKS 215a (AGV) \cite{jungheinrichEKS215a}.}
The automated high-lift truck covers \emph{Storage \& Transport}, including retrieving, moving, storing, and delivering pallets and special load carriers. 
Task processing, navigation and positioning, mechanism actuation, energy management, and system interaction are explicitly described. 
The robot provides locomotion, perception, localization, charging, communication, computing, load handling, and safety through its mobile platform, reflector-based laser navigation, adjustable forks, lithium-ion battery, scanners, human--machine interaction, and communication interface. 
The description documents reflector-based navigation and communication with a fleet-management but does not specify where route-selection and navigation-related decisions are made.
Obstacles cause the vehicle to stop within its assigned movement area. 
The predefined route structure and centralized coordination support its classification as an AGV.

\textit{Case 6: ek robotics X MOVE 600 (AGV) \cite{ekRoboticsXMove600}.}
The carrier platform represents the point-to-point transport of medium and heavy loads within \emph{Storage \& Transport}. 
Its actions include receiving and executing transport orders, navigation and positioning, energy management, and interaction with the fleet-management system. 
Its hardware and capabilities comprise a mobile platform, hybrid contour- and reflector-based localization, energy provision, communication and processing components, load support, and safety-related functions. 
The fleet-management system assigns transport orders and planned routes, while the product description does not evidence decentralized path selection or adaptive decision-making by the vehicle. 
It was consequently reference-classified as an AGV despite using natural-contour information for localization.

\textit{Case 7: KUKA KMP 600P (AMR) \cite{kukaMobileRobotics}.}
The compact carrier platform represents \emph{Storage \& Transport}, particularly point-to-point transport and the staging or delivery of loads. 
The description provides evidence for task processing and execution, navigation and positioning, identification using QR codes, optional mechanism actuation through a lifting unit, energy management, and interaction with the surrounding system. 
Its capability and hardware profile includes locomotion, perception, localization, charging, communication, computing, optional load handling, and safety. 
Free SLAM navigation, QR-based positioning, onboard obstacle detection and avoidance, and fleet-system integration indicate a hybrid locus of control. 
The system was therefore reference-classified as an AMR, with at least the autonomy level \emph{Orientation \& Interaction}.
Its configuration nevertheless remains close to that of Case~6 and to the boundary of the AGV class.

\textit{Case 8: KUKA KMR iisy (AMR) \cite{kukaMobileRobotics}.}
The mobile platform with a manipulator covers several application clusters, including \emph{Storage \& Transport}, \emph{Machine Tending \& Process Supply}, and \emph{Palletizing \& Depalletizing}. 
Its operational tasks include transporting and providing materials, loading and unloading machines, picking and placing components, and pallet handling. 
Accordingly, the case combines task processing, navigation, identification, pick and place, energy management, and interaction and collaboration. 
The mobile platform, robot arm, cameras, laser scanners, computing and communication components, charging equipment, and safety components provide all nine capability categories, including load handling and manipulation. 
SLAM navigation, QR-based workstation positioning, and onboard detection of people and obstacles support its classification as an AMR at the levels \emph{Orientation \& Interaction} and \emph{Context Awareness}.

\textit{Case 9: AGILOX OCF (AMR) \cite{agiloxOCF}.}
The omnidirectional counterbalanced forklift represents \emph{Storage \& Transport} and performs tasks such as retrieving, transporting, lifting, and delivering pallets or other load carriers. 
Its actions comprise task processing, navigation and positioning, optional identification, coupling and decoupling, mechanism actuation, and interaction and collaboration. 
The corresponding capabilities and hardware include locomotion, perception, localization, communication, computing, load handling, charging, and safety, with forks serving as the principal interaction mechanism. 
The description provides natural-feature navigation, autonomous obstacle avoidance, decentralized task allocation among vehicles, and communication with other robots and peripheral equipment.
The robot was therefore classified as an AMR and additionally represents characteristics of \emph{Adaption \& Decision-Making}.

Together, the cases demonstrate that the taxonomy can represent systems ranging from remotely controlled MRs to centrally coordinated transport AGVs and decentralized AMRs. 
They also show why individual components or navigation technologies cannot determine the final robot class in isolation. 

\subsection{Independent Rater Evaluation}
Given the exploratory pilot character of the taxonomy evaluation, 12 raters from academia were asked to classify three randomly assigned cases from the nine cases presented.
Every rater approved consent to participate.
Each case was assessed by four raters, resulting in 36 final classifications.
This sample size is consistent with the rule of thumb proposed by \cite{julious2005sample} for pilot investigations when limited prior information is available.
The raters received textual case descriptions without images of the robots, together with a classification handout.
No communication or consensus process between raters was permitted during classification.
Before assessing the cases, the raters indicated whether they were familiar with the terms MR, AGV, and AMR and whether they already had their own working understanding of the distinction between them. 
These questions were used to describe the raters' prior conceptual familiarity rather than to exclude participants.
In the material supplied to the raters, the cases were presented using neutral case IDs, while product- and class-indicating labels and source links were deleted or classifying terms were replaced with the word robot. 
Raters were instructed to use only the supplied descriptions and not to assume undocumented functions.

\begin{figure}[htbp]
\centering
\includegraphics[width=\linewidth]{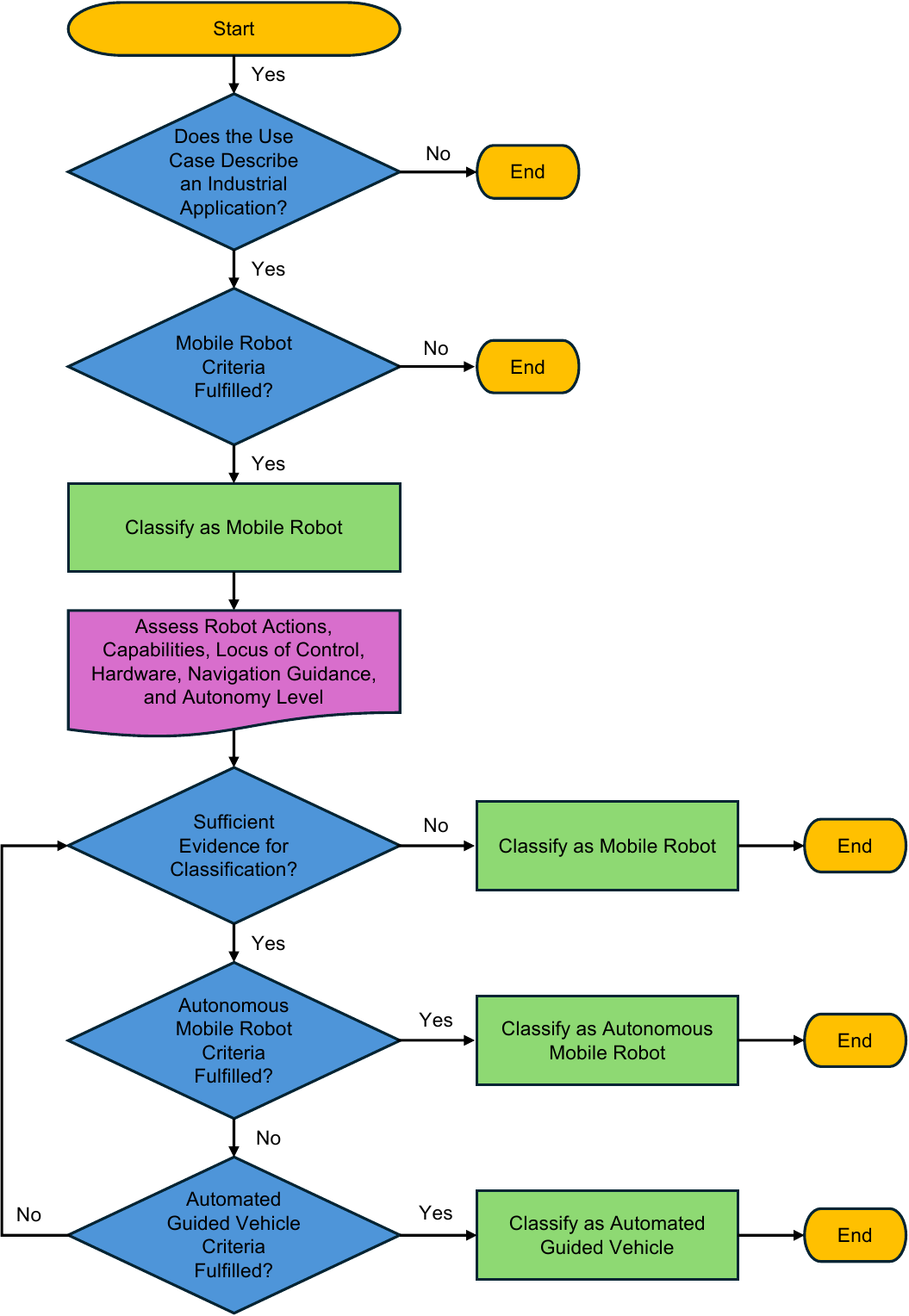}
\caption{Flowchart for the classification of mobile robots (MRs), automated guided vehicles (AGVs), and autonomous mobile robots (AMRs).}
\label{fig:flowchart}
\end{figure}

The classification procedure is summarized in Fig.~\ref{fig:flowchart}, which was also included in the handout. 
First, the raters assessed whether the description concerned an industrial application and assigned all applicable application clusters. 
They then examined whether the basic MR criteria were fulfilled. 
Cases outside the industrial scope or not describing an MR could be excluded at this stage.
The raters identified the documented robot actions, capabilities, locus of control, hardware characteristics, navigation guidance principles and their technical realizations, and autonomy maturity levels. 
They then assessed whether the available information was sufficient to distinguish an AGV from an AMR.
This decision was based on the class-defining criteria rather than on the number of matching characteristics. 
Missing information on single characteristics was acceptable when it did not affect the distinction. 
Otherwise, the robot remained classified as an MR.
If sufficient evidence was available, the AMR criteria were examined first.
When these criteria were not sufficiently evidenced or were contradicted, the raters subsequently applied the AGV criteria. 
Each final response recorded exactly one of five classifications: outside the taxonomy scope, not an MR, MR, AGV, or AMR.
MR represents the least specific supported robot class within the taxonomy, although every AGV and AMR also structurally satisfies the general MR definition. 
Finally, the raters indicated high, moderate, or low subjective confidence in their classification.
For each characteristic, the handout distinguished three evidence states: \emph{Y} indicated that a property was explicitly mentioned, \emph{P} that it was probably implied but not explicitly documented, and \emph{N} that it was absent or could not be established from the description. 

Inter-rater agreement for the final nominal classifications was quantified using Fleiss' $\kappa$ across nine cases with four ratings per case. 
The manufacturer-provided labels were not included as an additional rater and were compared separately using exact concordance. 
Nominal Krippendorff's $\alpha$ was calculated as a sensitivity measure. 
To assess the influence of individual cases, Fleiss' $\kappa$ was recalculated nine times, each time excluding one case.
Table~\ref{tab:rater-results} summarizes the 36 final classifications. Overall, 31 assignments matched the use case classification (86.1\%). 
Agreement was highest for AGVs (91.7\%) and identical for MRs and AMRs (83.3\% each). 
Five cases were classified unanimously, three produced a 3:1 distribution, and one MR case was evenly divided between MR and AMR. 
For all eight cases with a unique majority, the majority classification matched the reference. 
All five divergent assignments involved the AMR category: two MR assignments and one AGV assignment were classified as AMR, whereas two AMR assignments were classified as AGV. 
Inter-rater agreement was $\bar{P}=0.759$ and Fleiss' $\kappa=0.636$. 
The leave-one-case-out ranges for Fleiss' $\kappa$ from 0.573--0.713. 
Nominal Krippendorff's $\alpha$ is $0.646$. 
The agreements are therefore considered substantial \cite{landis1977application,krippendorff2011computing}.
Of the 36 classifications, 26 (72.2\%) were made with high confidence and 10 (27.8\%) with moderate confidence. 
No classification was assigned low confidence.
Agreement with the manufacturer classification was 92.3\% (24/26) for high-confidence assessments and 70.0\% (7/10) for moderate-confidence assessments.
Three of the five divergent classifications were made with moderate confidence, whereas two were made with high confidence.

\begin{table}[t]
\caption{Independent rater classifications, agreement, and confidence}
\label{tab:rater-results}
\centering
\begingroup
\renewcommand{\arraystretch}{1.12}
\begin{tabular*}{\columnwidth}{@{\extracolsep{\fill}}lrrrc@{}}
\hline
Reference & \multicolumn{3}{c}{Rater classification} & Reference \\
\cline{2-4}
class & MR & AGV & AMR & agreement \\
\hline
MR (Cases 1--3)  & 10 & 0  & 2  & 83.3\% \\
AGV (Cases 4--6) & 0  & 11 & 1  & 91.7\% \\
AMR (Cases 7--9) & 0  & 2  & 10 & 83.3\% \\
\hline
Total            & 10 & 13 & 13 & 86.1\% \\
\hline
\multicolumn{4}{@{}l}{Observed pairwise agreement, $\bar{P}$}
& 0.759 \\
\multicolumn{4}{@{}l}{Fleiss' $\kappa$}
& 0.636 \\
\multicolumn{4}{@{}l}{Leave-one-case-out $\kappa$ range}
& 0.573--0.713 \\
\multicolumn{4}{@{}l}{Krippendorff's $\alpha$ (nominal)}
& 0.646 \\
\hline
\multicolumn{4}{@{}l}{High confidence ($24/26$)}
& 92.3\% \\
\multicolumn{4}{@{}l}{Moderate confidence ($7/10$)}
& 70.0\% \\
\hline
\end{tabular*}
\endgroup
\end{table}

\section{Discussion} \label{sec:discussion}
The evaluation indicates that the proposed taxonomy enables a structured and largely consistent classification of MRs, AGVs, and AMRs, while also revealing the limitations of classifications based exclusively on manufacturer descriptions. 

\subsection{Quantitative and Qualitative Discussion}
The agreement of 86.1\% with the use cases, Fleiss' $\kappa=0.636$, and nominal Krippendorff's $\alpha=0.646$ support the initial applicability of the classification procedure. 
The leave-one-case-out range of 0.573--0.713 further indicates that the result was not determined by a single case. 
Nevertheless, the observed disagreements show that classification remains dependent on the availability, completeness, and clarity of the documented product information.
The manufacturer-provided labels were used as external reference labels rather than as independently verified ground truth. 
Concordance therefore indicates whether the technical descriptions support the manufacturers' chosen terminology.
Ten of the twelve raters reported having their own prior understanding of the distinction between MR, AGV, and AMR.
Although rater agreement was higher for high-confidence assessments, two divergent classifications were also made with high confidence, including one in Case~9, for which all four raters reported high confidence despite reaching different conclusions.
The remaining deviations therefore cannot simply be attributed to unfamiliarity with the terminology. 
Instead, the four cases with divergent classifications illustrate how promotional language, optional configurations, and insufficiently specified control architectures can encourage different interpretations of the same product description.
The four disputed cases were associated primarily with incomplete or ambiguous product descriptions. 
Case~2 was divided equally between MR and AMR because terms such as ``autonomous carrier'' and usable ``integrated robot arm'' suggest autonomy without documenting autonomous localization, route selection, or decision-making \cite{neobotixMP400}. 
Case~5 mentions reflector-based laser navigation, VDA\,5050, and a fleet control but does not specify the division of navigation and control functions between vehicle and system \cite{jungheinrichEKS215a}. 
In Case~7, the combination of SLAM and QR codes leaves unclear whether the codes merely improve positioning or constrain the route and the locus of control is also unspecified \cite{kukaMobileRobotics}. 
Case~9 refers to ``swarm intelligence'' and dynamic task allocation without indicating whether decisions are made onboard, in shared middleware, or by an external coordinator \cite{agiloxOCF}. 
Thus, advanced components and system-level behavior could be interpreted as onboard autonomy even when the class-defining evidence remained incomplete.
Taken together, these cases indicate that the remaining classification uncertainty primarily originates from ambiguous or incomplete product evidence rather than from explicitly contradictory taxonomy criteria, which is also confirmed by interviews with the raters. 
In particular, manufacturers frequently describe technological components, potential applications, and expected system behavior without clearly separating installed capabilities from optional extensions or robot-level functions from system-level services. 
A more transparent description of navigation constraints, autonomous decisions, the locus of control, and configuration-specific functions would therefore improve both classification consistency and product comparability.

The contribution of the taxonomy narrows down to the separation and connection of industrial applications, operational tasks, robot actions, capabilities, and hardware. 
This structure prevents characteristics from different abstraction levels from being treated as equivalent classification criteria. 
Classification depends on the documented interaction between technical components, operational capabilities, navigation principles, and control allocation. 
For industrial practitioners, this distinction supports a requirements-oriented assessment that begins with the intended process rather than the manufacturer's product label. 
The taxonomy allows operational requirements to be translated into necessary robot actions, enabling capabilities, and corresponding hardware characteristics. 
It can therefore support procurement, product comparison, and the preparation of requirement specifications. 
However, it does not replace application-specific assessments of safety, infrastructure, integration, performance, or economic feasibility.
The operational-task mappings also reveal areas that are not characteristically covered by current MR, AGV, or AMR configurations. 
Transport, staging, and material provision are broadly represented, whereas several activities in assembly, joining, machining, surface treatment, and packaging require additional manipulation, process-specific tooling, or advanced adaptive capabilities. 
A negative entry in the mapping tables does not indicate that a task is technically impossible for a mobile system. 
Rather, it identifies a capability gap between established robot configurations and the requirements of the respective industrial process. 
These gaps provide opportunities for new products, mobile manipulation concepts, specialized functional modules, and future research on integrated production and logistics systems.
From a methodological perspective, the results indicate that the adapted ETDP was suitable for structuring a phenomenon whose evidence spans several abstraction levels.
The transferable methodological insight therefore lies not in the five robot-specific layers themselves, but in the procedure of establishing conceptual boundaries from theory, testing coverage against practical objects, explicitly constructing and relating abstraction layers, and evaluating the resulting artifact through independent application.

\subsection{Reflections on Autonomy, Automation, Humanoids and Emerging Technologies}
Robot terminology and the associated actions and capabilities evolve with technological development, continually introducing new classification ambiguities \cite{10.3389/frobt.2026.1837981}. 
Automation derives from the Greek \emph{automatos}, meaning ``self-acting'' or ``self-moving,'' whereas autonomy derives from \emph{autonomia}, meaning ``self-governance'' \cite{smithers1997autonomy}. 
In engineering, autonomy refers to independent decision-making rather than philosophical free will. 
The IEEE Robotics and Automation Society describes automation research as pursuing efficiency, productivity, quality, and reliability, including autonomously operating systems in structured environments \cite{goldberg2012automation}. 
IEEE~1872-2015 distinguishes automated robots performing scripted, nonadaptive tasks from fully autonomous robots adapting to operational and environmental conditions without human intervention \cite{ieee1872-2015}. 
Automation and autonomy are therefore related rather than mutually exclusive. 
Their relevant distinction concerns the degree and locus of task-specific adaptation and decision-making.

Similar conceptual changes concern cognition, often understood as information processing involving perception, memory, reasoning, and planning \cite{vernon2007survey}. 
This is particularly relevant for humanoids, whose human-inspired morphology does not establish autonomous or cognitive capabilities. 
A humanoid with documented locomotion but insufficient evidence of autonomous navigation or decision-making can therefore only be classified as an MR, even if marketing suggests future AMR functionality. 
Literature already addresses this gap by distinguishing mobility and locomotion, manipulation, cognition, and safety and security for humanoids \cite{jordan2026humanoidNavigator}. 
As these capabilities mature, the taxonomy can incorporate cognition as an additional capability and extend the existing action ``task processing and execution'' toward planning, reasoning, and adaptive execution.
Other related robots for example ground-mobile warehouse shuttles capable of entering or climbing storage racks through specialized attachments provide another technological example \cite{chen2023warehouses}. 
Their additional hardware enables corresponding capabilities and actions without contradicting the underlying MR, AGV, and AMR classification. 
Whether such a robot is independently classifiable or a component of a larger storage system depends on the system boundary and the allocation of operational control. 
These examples demonstrate that emerging robot types can be integrated by extending the taxonomy's capabilities, actions, and hardware rather than redefining its fundamental classes.

\subsection{Limitations and Future Research}
The evaluation has several limitations. 
First, although this taxonomy is the first to be evaluated by independent raters, the empirical assessment was based on nine selected robot cases and twelve raters.
The resulting agreement measures should therefore be interpreted as exploratory indicators of classification consistency rather than as population-level estimates. 
Because each rater assessed only three cases, the design also limits the assessment of individual rater effects and systematic differences between participant groups.
Second, the classification relied on publicly available manufacturer descriptions rather than direct inspection, technical documentation, or operational testing. The classification consequently represents an evidence-based reference rather than an independently verified ground truth. Although the disputed cases indicate that incomplete or ambiguous descriptions contributed to divergent assignments, the study design cannot conclusively separate documentation-related uncertainty from differences in the interpretation of individual taxonomy criteria. 
Third, all evaluated cases described industrial MRs. 
Consequently, the branches for applications outside the industrial scope and for systems that do not qualify as MRs, AGVs, and AMRs were not empirically examined. 
Moreover, the reported agreement measures refer to the final robot classification and do not separately establish the reliability of every taxonomy level. 

Future research should therefore extend the evaluation to a larger and heterogeneous set of products, application domains, and raters. 
This should include non-robotic industrial equipment, out-of-scope cases, flying robots, and configurations with deliberately ambiguous system boundaries. 
Additional studies should examine the individual taxonomy levels separately, compare classifications based on marketing material with those based on verified technical documentation, and assess whether clearer evidence requirements improve classification consistency. 
Studies that classify the observable characteristics of robots into the taxonomy without relying on technical descriptions can also be helpful in this regard.
The taxonomy is intended to be expanded by the community.
Finally, translating the classification rules into a digital decision-support tool could support structured product comparison, the preparation of requirement specifications, and the systematic identification of missing information in manufacturer documentation.
Based on the flowchart, the tool systematically queries users about their requirements and compares them with a database of robots to identify the most suitable products.

\section{Conclusion} \label{sec:conclusion}
The inconsistent use of MR, AGV, and AMR prevents the reliable comparison of industrial MRs and can lead to unclear requirements in research, procurement, and system integration. 
This work addressed this problem by developing a layered taxonomy that connects industrial applications and operational tasks with robot actions, capabilities, and hardware. 
The independent evaluation demonstrates that the taxonomy supports a largely consistent and practically applicable classification of heterogeneous robot systems. 
Remaining disagreements were concentrated in cases with incomplete or ambiguous manufacturer information, particularly regarding autonomy and the locus of control. 
The taxonomy therefore achieves its objective of providing a shared, evidence-based structure for classification while also making missing information and technological gaps explicit. 
Future work will extend its validation to additional products, users, and emerging robot technologies.


 
%

\bibliography{bib.bib}

@article{jahn2020taxonomy,
  title={A taxonomy for mobile robots: Types, applications, capabilities, implementations, requirements, and challenges},
  author={Jahn, Uwe and He{\ss}, Daniel and Stampa, Merlin and Sutorma, Andreas and R{\"o}hrig, Christof and Schulz, Peter and Wolff, Carsten},
  journal={Robotics},
  volume={9},
  number={4},
  pages={109},
  year={2020},
  publisher={MDPI}
}

@article{Saeedvand_Jafari_Aghdasi_Baltes_2019, 
    title={A comprehensive survey on humanoid robot development}, 
    volume={34}, 
    DOI={10.1017/S0269888919000158}, 
    journal={The Knowledge Engineering Review}, 
    author={Saeedvand, Saeed and Jafari, Masoumeh and Aghdasi, Hadi S. and Baltes, Jacky}, 
    year={2019}, 
    pages={e20}
}

@article{Taxonomy_MHequipment,
author = {García-Cáceres, Rafael and Torres-Hernández, Germán and Delgado-Tobón, Arnoldo},
year = {2022},
month = {06},
pages = {e2111679},
title = {Taxonomy of Material handling equipment selection methods at distribution centers},
volume = {38},
journal = {Cuadernos de Administración},
doi = {10.25100/cdea.v38i73.11679}
}

@Article{robotics9020032,
AUTHOR = {Russo, Matteo and Ceccarelli, Marco},
TITLE = {A Survey on Mechanical Solutions for Hybrid Mobile Robots},
JOURNAL = {Robotics},
VOLUME = {9},
YEAR = {2020},
NUMBER = {2},
ARTICLE-NUMBER = {32},
URL = {https://www.mdpi.com/2218-6581/9/2/32},
ISSN = {2218-6581},
DOI = {10.3390/robotics9020032}
}

@article{RAMASUBRAMANIAN20221083,
title = {Review and application of Edge AI solutions for mobile collaborative robotic platforms},
journal = {Procedia CIRP},
volume = {107},
pages = {1083-1088},
year = {2022},
note = {Leading manufacturing systems transformation – Proceedings of the 55th CIRP Conference on Manufacturing Systems 2022},
issn = {2212-8271},
doi = {https://doi.org/10.1016/j.procir.2022.05.112},
url = {https://www.sciencedirect.com/science/article/pii/S2212827122003961},
author = {Aswin K Ramasubramanian and Robins Mathew and Inder Preet and Nikolaos Papakostas}
}

@ARTICLE{goldberg2012automation,
  author={Goldberg, Ken},
  journal={IEEE Transactions on Automation Science and Engineering}, 
  title={What Is Automation?}, 
  year={2012},
  volume={9},
  number={1},
  pages={1-2},
  doi={10.1109/TASE.2011.2178910}}

@article{FRAGAPANE2021405,
title = {Planning and control of autonomous mobile robots for intralogistics: Literature review and research agenda},
journal = {European Journal of Operational Research},
volume = {294},
number = {2},
pages = {405-426},
year = {2021},
issn = {0377-2217},
doi = {https://doi.org/10.1016/j.ejor.2021.01.019},
url = {https://www.sciencedirect.com/science/article/pii/S0377221721000217},
author = {Giuseppe Fragapane and René {de Koster} and Fabio Sgarbossa and Jan Ola Strandhagen}
}

@article{LIU2023pathplanning,
title = {Path planning techniques for mobile robots: Review and prospect},
journal = {Expert Systems with Applications},
volume = {227},
pages = {120254},
year = {2023},
issn = {0957-4174},
doi = {https://doi.org/10.1016/j.eswa.2023.120254},
url = {https://www.sciencedirect.com/science/article/pii/S095741742300756X},
author = {Lixing Liu and Xu Wang and Xin Yang and Hongjie Liu and Jianping Li and Pengfei Wang}
}

@ARTICLE{aizat2023navigationApproaches,
  author={Aizat, Muhammad and Azmin, Ahmad and Rahiman, Wan},
  journal={IEEE Access}, 
  title={A Survey on Navigation Approaches for Automated Guided Vehicle Robots in Dynamic Surrounding}, 
  year={2023},
  volume={11},
  number={},
  pages={33934-33955},
  doi={10.1109/ACCESS.2023.3263734}}

@article{saeid2025reviewAutonomousNavigation,
author = {Nahavandi, Saeid and Alizadehsani, Roohallah and Nahavandi, Darius and Mohamed, Shady and Mohajer, Navid and Rokonuzzaman, Mohammad and Hossain, Ibrahim},
title = {A Comprehensive Review on Autonomous Navigation},
year = {2025},
issue_date = {September 2025},
publisher = {Association for Computing Machinery},
address = {New York, NY, USA},
volume = {57},
number = {9},
issn = {0360-0300},
url = {https://doi.org/10.1145/3727642},
doi = {10.1145/3727642},
journal = {ACM Comput. Surv.},
month = may,
articleno = {234},
numpages = {67}
}

@article{PEDERSEN2016robotSkills,
title = {Robot skills for manufacturing: From concept to industrial deployment},
journal = {Robotics and Computer-Integrated Manufacturing},
volume = {37},
pages = {282-291},
year = {2016},
issn = {0736-5845},
doi = {https://doi.org/10.1016/j.rcim.2015.04.002},
url = {https://www.sciencedirect.com/science/article/pii/S0736584515000575},
author = {Mikkel Rath Pedersen and Lazaros Nalpantidis and Rasmus Skovgaard Andersen and Casper Schou and Simon Bøgh and Volker Krüger and Ole Madsen}
}

@inproceedings{bogh2012doesyourrobothasskills,
author = {Bøgh, Simon and Rosenlund, Oluf and Pedersen, Mikkel and Krueger, Volker and Madsen, Ole},
year = {2012},
month = {01},
pages = {},
title = {Does your Robot have Skills?},
booktitle = {Proceedings of the 43rd International Symposium on Robotics}
}

@article{GU2007warehouseOperations,
title = {Research on warehouse operation: A comprehensive review},
journal = {European Journal of Operational Research},
volume = {177},
number = {1},
pages = {1-21},
year = {2007},
issn = {0377-2217},
doi = {https://doi.org/10.1016/j.ejor.2006.02.025},
url = {https://www.sciencedirect.com/science/article/pii/S0377221706001056},
author = {Jinxiang Gu and Marc Goetschalckx and Leon F. McGinnis}
}

@article{martinez2014taxonomy,
  title={A taxonomy of vision systems for ground mobile robots},
  author={Martinez-Gomez, Jesus and Fernandez-Caballero, Antonio and Garcia-Varea, Ismael and Rodriguez, Luis and Romero-Gonzalez, Cristina},
  journal={International Journal of Advanced Robotic Systems},
  volume={11},
  number={7},
  pages={111},
  year={2014},
  publisher={SAGE Publications Sage UK: London, England}
}

@article{mikolajczyk2023energy,
  title={Energy sources of mobile robot power systems: A systematic review and comparison of efficiency},
  author={Miko{\l}ajczyk, Tadeusz and Miko{\l}ajewski, Dariusz and K{\l}odowski, Adam and {\L}ukaszewicz, Andrzej and Miko{\l}ajewska, Emilia and Paczkowski, Tomasz and Macko, Marek and Skornia, Marika},
  journal={Applied Sciences},
  volume={13},
  number={13},
  pages={7547},
  year={2023},
  publisher={MDPI},
  doi = {10.3390/app13137547}
}

@article{isaka2025taxonomic,
  title={Taxonomic Robot Identifiers: Toward General Classification and Oversight for Autonomous Systems},
  author={Isaka, Satoru},
  journal={IEEE Access},
  year={2025},
  publisher={IEEE},
  doi={10.1109/ACCESS.2025.3578870}
}

@article{bruzzone2012locomotion,
  title={Locomotion systems for ground mobile robots in unstructured environments},
  author={Bruzzone, Luca and Quaglia, Giuseppe},
  journal={Mechanical sciences},
  volume={3},
  number={2},
  pages={49--62},
  year={2012},
  publisher={Copernicus Publications G{\"o}ttingen, Germany},
  doi = {10.5194/ms-3-49-2012}
}

@article{liu2024review,
  title={A review of sensing technologies for indoor autonomous mobile robots},
  author={Liu, Yu and Wang, Shuting and Xie, Yuanlong and Xiong, Tifan and Wu, Mingyuan},
  journal={Sensors},
  volume={24},
  number={4},
  pages={1222},
  year={2024},
  publisher={MDPI}
}

@article{lackner2024review,
  title={Review of autonomous mobile robots in intralogistics: state-of-the-art, limitations and research gaps},
  author={Lackner, Thorge and Hermann, Julian and Kuhn, Christian and Palm, Daniel},
  journal={Procedia CIRP},
  volume={130},
  pages={930--935},
  year={2024},
  publisher={Elsevier}
}

@article{leong2024exploring,
  title={Exploring autonomous load-carrying mobile robots in indoor settings: A comprehensive review},
  author={Leong, Pui Yee and Ahmad, Nur Syazreen},
  journal={IEEE Access},
  volume={12},
  pages={131395--131417},
  year={2024},
  publisher={IEEE}
}

@article{dhillon2002robot,
  title={Robot systems reliability and safety: A review},
  author={Dhillon, BS and Fashandi, ARM and Liu, KL},
  journal={Journal of quality in maintenance engineering},
  volume={8},
  number={3},
  pages={170--212},
  year={2002},
  publisher={MCB UP Ltd}
}

@inproceedings{linjawi2018towards,
  title={Towards a comprehensive taxonomy for characterizing robots},
  author={Linjawi, Manal and Moore, Roger K},
  booktitle={Annual Conference Towards Autonomous Robotic Systems},
  pages={381--392},
  year={2018},
  organization={Springer}
}

@book{burgess2020conceptual,
  title={Conceptual engineering and conceptual ethics},
  author={Burgess, Alexis and Cappelen, Herman and Plunkett, David},
  year={2020},
  publisher={Oxford University Press}
}

@article{kundisch2022update,
  title={An update for taxonomy designers: methodological guidance from information systems research},
  author={Kundisch, Dennis and Muntermann, Jan and Oberl{\"a}nder, Anna Maria and Rau, Daniel and R{\"o}glinger, Maximilian and Schoormann, Thorsten and Szopinski, Daniel},
  journal={Business \& Information Systems Engineering},
  volume={64},
  number={4},
  pages={421--439},
  year={2022},
  publisher={Springer}
}

@article{nickerson2013method,
  title={A method for taxonomy development and its application in information systems},
  author={Nickerson, Robert C and Varshney, Upkar and Muntermann, Jan},
  journal={European journal of information systems},
  volume={22},
  number={3},
  pages={336--359},
  year={2013},
  publisher={Taylor \& Francis}
}

@misc{statista2026industrialrobotics,
  author       = {{Statista Market Insights}},
  title        = {Industrial Robotics -- Worldwide},
  year         = {2026},
  howpublished = {Statista Market Forecast. [Online]. Available:
                  \url{https://www.statista.com/outlook/tmo/robotics/industrial-robotics/worldwide#revenue}},
  note         = {Accessed: Jul. 25, 2026}
}

@misc{blackberry2025roboticsindustries,
  author       = {{BlackBerry}},
  title        = {Use of Robotics in Leading Industries Worldwide in 2025},
  year         = {2025},
  month        = nov,
  howpublished = {Statista. [Online]. Available:
                  \url{https://www.statista.com/statistics/1613175/use-of-robotics-in-leading-industries/}},
  note         = {Accessed: Jul. 25, 2026}
}

@misc{blackberry2025roboticsdeployment,
  author       = {{BlackBerry}},
  title        = {Top Factors for the Deployment of Robotics Within Global Enterprises in 2025},
  year         = {2025},
  month        = nov,
  howpublished = {Statista. [Online]. Available:
                  \url{https://www.statista.com/statistics/1613207/top-factors-for-deploying-robotics-global-enterprise/}},
  note         = {Accessed: Jul. 25, 2026}
}

@misc{blackberry2025roboticstasks,
  author       = {{BlackBerry}},
  title        = {Main tasks robotics are trusted to handle in organizations globally in 2025},
  year         = {2025},
  month        = apr,
  howpublished = {Statista. [Online]. Available:
                  \url{https://www.statista.com/statistics/1613230/tasks-robotics-are-most-trusted-to-handle/}},
  note         = {Accessed: Jul. 25, 2026}
}

@article{franke2026automated,
  title={Automated and Autonomous Mobile Robots in Warehousing: Definitions, Autonomy Levels, and Research Directions},
  author={Franke, Sven and de Koster, Ren{\'e} and Reining, Christopher and Celik, Havva and Kirchheim, Alice},
  journal={Journal of Intelligent \& Robotic Systems},
  year={2026},
  publisher={Springer}
}

@book{siegwart2011introduction,
  title={Introduction to autonomous mobile robots},
  author={Siegwart, Roland and Nourbakhsh, Illah Reza and Scaramuzza, Davide},
  year={2011},
  publisher={MIT press}
}

@article{julious2005sample,
  title={Sample size of 12 per group rule of thumb for a pilot study},
  author={Julious, Steven A},
  journal={Pharmaceutical Statistics: The Journal of Applied Statistics in the Pharmaceutical Industry},
  volume={4},
  number={4},
  pages={287--291},
  year={2005},
  publisher={Wiley Online Library}
}

@techreport{iso37168_2022,
  author       = {{International Organization for Standardization}},
  title        = {{Smart community infrastructures — Guidance on smart transportation by Electric, Connected and Autonomous Vehicles (eCAVs) and its application to on-demand responsive passenger services with shared vehicles}},
  institution  = {ISO},
  year         = {2022},
  type         = {International Standard},
  number       = {ISO 37168:2022(en)},
  address      = {Geneva, Switzerland},
  url         =  {https://www.iso.org/obp/ui/en/#iso:std:iso:37168:ed-1:v1:en}
}

@techreport{iso22133_2026,
  author       = {{International Organization for Standardization}},
  title        = {{Road vehicles — Test object monitoring and control for active safety and automated/autonomous vehicle testing — Functional requirements, specifications and communication protocol}},
  institution  = {ISO},
  year         = {2026},
  type         = {International Standard},
  number       = {ISO 22133:2026(en)},
  address      = {Geneva, Switzerland},
  url         =  {https://www.iso.org/obp/ui/en/#iso:std:iso:22133:ed-1:v1:en}
}

@misc{statistaLeadingRobotCompanies,
  author       = {Scholle, K.},
  title        = {Leading Robotics Companies Worldwide in 2026, by Market Capitalization},
  howpublished = {Statista},
  year         = {2026},
  month        = jul,
  url          = {https://www.statista.com/statistics/1411453/leading-robot-companies-market-cap-worldwide/},
  note         = {Accessed: Jul. 31, 2026}
}

@misc{statistaIndustrialRoboticsKeyPlayers,
  author       = {{Statista Market Insights}},
  title        = {Industrial Robotics---Worldwide},
  howpublished = {Statista},
  year         = {2025},
  month        = oct,
  url          = {https://www.statista.com/outlook/tmo/robotics/industrial-robotics/worldwide},
  note         = {Section ``Key Players''; accessed: Jul. 31, 2026}
}

@misc{statistaIndustrialRobotManufacturers,
  author       = {{Statista}},
  title        = {Wichtige Hersteller von Industrierobotern weltweit nach Umsatz im Jahr 2023},
  howpublished = {Statista GmbH},
  year         = {2025},
  url          = {https://de.statista.com/statistik/daten/studie/283520/umfrage/wichtigste-hersteller-von-industrierobotern-nach-umsatz/},
  note         = {In German; accessed: Jul. 31, 2026}
}

@techreport{ISO7498_1,
  author      = {{International Organization for Standardization} and
                 {International Electrotechnical Commission}},
  title       = {Information Technology---Open Systems Interconnection---Basic Reference Model: The Basic Model},
  institution = {{ISO/IEC}},
  type        = {International Standard},
  number      = {ISO/IEC 7498-1:1994},
  address     = {Geneva, Switzerland},
  year        = {1994},
  month       = nov,
  url         = {https://www.iso.org/standard/20269.html}
}

@article{sun2021soft,
  title={Soft mobile robots: A review of soft robotic locomotion modes},
  author={Sun, Yinan and Abudula, Aihaitijiang and Yang, Hao and Chiang, Shou-Shan and Wan, Zhenyu and Ozel, Selim and Hall, Robin and Skorina, Erik and Luo, Ming and Onal, Cagdas D},
  journal={Current Robotics Reports},
  volume={2},
  number={4},
  pages={371--397},
  year={2021},
  publisher={Springer}
}

@article{pinskier2022softRobotDesign,
  author  = {Pinskier, Joshua and Howard, David},
  title   = {From Bioinspiration to Computer Generation: Developments in Autonomous Soft Robot Design},
  journal = {Advanced Intelligent Systems},
  year    = {2022},
  volume  = {4},
  number  = {1},
  pages   = {2100086},
  doi     = {10.1002/aisy.202100086}
}

@book{siciliano2016springerHandbook,
  editor    = {Siciliano, Bruno and Khatib, Oussama},
  title     = {Springer Handbook of Robotics},
  edition   = {2nd},
  series    = {Springer Handbooks},
  publisher = {Springer International Publishing},
  address   = {Cham, Switzerland},
  year      = {2016},
  isbn      = {978-3-319-32552-1},
  doi       = {10.1007/978-3-319-32552-1}
}

@inproceedings{papa2018safetyConcepts,
  author    = {Papa, Maximilian and Kaselautzke, David and Stuja, Kemajl and W{\"o}lfel, Walter},
  title     = {Different Safety Certifiable Concepts for Mobile Robots in Industrial Environments},
  booktitle = {Proceedings of the 29th DAAAM International Symposium},
  editor    = {Katalinic, Branko},
  series    = {Annals of DAAAM and Proceedings},
  volume    = {29},
  number    = {1},
  pages     = {791--800},
  publisher = {DAAAM International},
  address   = {Vienna, Austria},
  year      = {2018},
  isbn      = {978-3-902734-20-4},
  doi       = {10.2507/29th.daaam.proceedings.115}
}

@article{ullah2024mobileRobotLocalization,
  author  = {Ullah, Inam and Adhikari, Deepak and Khan, Habib and Anwar, Muhammad Shahid and Ahmad, Shabir and Bai, Xiaoshan},
  title   = {Mobile Robot Localization: Current Challenges and Future Prospective},
  journal = {Computer Science Review},
  year    = {2024},
  volume  = {53},
  pages   = {100651},
  doi     = {10.1016/j.cosrev.2024.100651}
}

@inproceedings{markis2019safetyMobileRobotSystems,
  author    = {Markis, Alexandra and Papa, Maximilian and Kaselautzke, David and Rathmair, Michael and Sattinger, Vinzenz and Brandst{\"o}tter, Mathias},
  title     = {Safety of Mobile Robot Systems in Industrial Applications},
  booktitle = {Proceedings of the Joint ARW \& OAGM Workshop 2019},
  editor    = {Roth, Peter M. and Pichler, Andreas and Sablatnig, Robert and St{\"u}bl, Gernot and Vincze, Markus},
  pages     = {26--31},
  publisher = {Verlag der Technischen Universit{\"a}t Graz},
  address   = {Steyr, Austria},
  year      = {2019},
  isbn      = {978-3-85125-663-5},
  doi       = {10.3217/978-3-85125-663-5-04}
}

@article{farooq2023powerSolutions,
  author  = {Farooq, Muhammad Umar and Eizad, Amre and Bae, Hyun-Ki},
  title   = {Power Solutions for Autonomous Mobile Robots: A Survey},
  journal = {Robotics and Autonomous Systems},
  year    = {2023},
  volume  = {159},
  pages   = {104285},
  doi     = {10.1016/j.robot.2022.104285}
}

@ARTICLE{ieee1872-2015,
  author={{IEEE} Robotics and Automation Society},
  journal={IEEE Std 1872-2015}, 
  title={IEEE Standard Ontologies for Robotics and Automation}, 
  year={2015},
  volume={},
  number={},
  pages={1-60},
  doi={10.1109/IEEESTD.2015.7084073}}

@article{huang2019mobile,
  title={Mobile robots in wireless sensor networks: A survey on tasks},
  author={Huang, Hailong and Savkin, Andrey V and Ding, Ming and Huang, Chao},
  journal={Computer Networks},
  volume={148},
  pages={1--19},
  year={2019},
  publisher={Elsevier}
}

@article{liang2023next,
  title={Next-generation energy harvesting and storage technologies for robots across all scales},
  author={Liang, Zexi and He, Jiarui and Hu, Chuangang and Pu, Xiong and Khani, Hadi and Dai, Liming and Fan, Donglei and Manthiram, Arumugam and Wang, Zhong-Lin},
  journal={Advanced Intelligent Systems},
  volume={5},
  number={4},
  pages={2200045},
  year={2023},
  publisher={Wiley Online Library}
}

@article{contreras2025mini,
  title={A mini-review on mobile manipulators with Variable Autonomy},
  author={Contreras, Cesar Alan and Rastegarpanah, Alireza and Chiou, Manolis and Stolkin, Rustam},
  journal={Frontiers in Robotics and AI},
  volume={12},
  pages={1540476},
  year={2025},
  publisher={Frontiers Media SA}
}

@article{gros2023unlocking,
  title={Unlocking the benefits of mobile manipulators for small and medium-sized enterprises: A comprehensive study},
  author={Gros, Jakob and Zatyagov, Denis and Papa, Maximilian and Colloseus, Cecilia and Ludwig, Stephan and Aschenbrenner, Doris},
  journal={Procedia CIRP},
  volume={120},
  pages={1339--1344},
  year={2023},
  publisher={Elsevier}
}

@article{waga2025survey,
  title={A survey on autonomous navigation for mobile robots: From traditional techniques to deep learning and large language models},
  author={Waga, Abderrahim and Benhlima, Said and Bekri, Ali and Abdouni, Jawad and Saber, Fatima Zahrae},
  journal={Journal of King Saud University Computer and Information Sciences},
  volume={37},
  number={7},
  pages={198},
  year={2025},
  publisher={Springer}
}

@article{hanenko2025slam,
  title={SLAM in navigation systems of autonomous mobile robots},
  author={Hanenko, Liudmyla and Storchak, Kamila and Shlianchak, Svitlana and Vorokhob, Maksym and Pitaichuk, Mylana},
  journal={Cybersecurity Providing in Information and Telecommunication Systems 2025},
  number={3991},
  pages={173--182},
  year={2025},
  publisher={Germany}
}

@article{alexander2025comprehensive,
  title={A comprehensive survey of path planning algorithms for autonomous systems and mobile robots: Traditional and modern approaches},
  author={Alexander, Anusha and Venkatesan, Kalaichelvi and Mounsef, Jinane and Ramanujam, Karthikeyan},
  journal={IEEE Access},
  year={2025},
  publisher={IEEE}
}

@article{andreasson2022sensors,
  title={Sensors for mobile robots},
  author={Andreasson, Henrik and Grisetti, Giorgio and Stoyanov, Todor and Pretto, Alberto},
  journal={arXiv preprint arXiv:2206.03223},
  year={2022}
}

@article{tagliavini2022wheeled,
  title={Wheeled mobile robots: state of the art overview and kinematic comparison among three omnidirectional locomotion strategies},
  author={Tagliavini, Luigi and Colucci, Giovanni and Botta, Andrea and Cavallone, Paride and Baglieri, Lorenzo and Quaglia, Giuseppe},
  journal={Journal of intelligent \& robotic systems},
  volume={106},
  number={3},
  pages={57},
  year={2022},
  publisher={Springer}
}

@article{taheri2020omnidirectional,
  title={Omnidirectional mobile robots, mechanisms and navigation approaches},
  author={Taheri, Hamid and Zhao, Chun Xia},
  journal={Mechanism and Machine Theory},
  volume={153},
  pages={103958},
  year={2020},
  publisher={Elsevier}
}

@misc{statistaTrustedRoboticsTasks,
  author       = {Taylor, Petroc},
  title        = {Tasks Robotics Are Most Trusted to Handle in Enterprises Worldwide 2025},
  year         = {2025},
  month        = jun,
  howpublished = {Statista},
  url          = {https://www.statista.com/statistics/1613230/tasks-robotics-are-most-trusted-to-handle/},
  note         = {Published June 13, 2025; accessed August 3, 2026}
}

@techreport{iso15531-1,
  author      = {{International Organization for Standardization}},
  title       = {{ISO 15531-1:2004}: Industrial Automation Systems and Integration---Industrial Manufacturing Management Data---Part 1: General Overview},
  institution = {International Organization for Standardization},
  address     = {Geneva, Switzerland},
  type        = {International Standard},
  number      = {ISO 15531-1:2004},
  year        = {2004},
  month       = mar,
  url         = {https://www.iso.org/standard/28144.html}
}

@article{kozlenkova2015role,
  title={The role of marketing channels in supply chain management},
  author={Kozlenkova, Irina V and Hult, G Tomas M and Lund, Donald J and Mena, Jeannette A and Kekec, Pinar},
  journal={Journal of retailing},
  volume={91},
  number={4},
  pages={586--609},
  year={2015},
  publisher={Elsevier}
}

@article{pereira2022towards,
  title={Towards Foodservice Robotics: a taxonomy of actions of foodservice workers and a critical review of supportive technology},
  author={Pereira, D{\'e}bora and Bozzato, Arianna and Dario, Paolo and Ciuti, Gastone},
  journal={IEEE Transactions on Automation Science and Engineering},
  volume={19},
  number={3},
  pages={1820--1858},
  year={2022},
  publisher={IEEE}
}

@inproceedings{menebroker2025mobile,
  title={Mobile robot collaboration in industrial applications: A structured survey},
  author={Menebr{\"o}ker, Fabian and Stadtler, Jannik and B{\"o}ckenkamp, Adrian and L{\"u}nsch, Dennis and Franke, Sven},
  booktitle={2025 IEEE 21st International Conference on Automation Science and Engineering (CASE)},
  pages={2428--2435},
  year={2025},
  organization={IEEE}
}

@article{peshkin1999cobots,
  title={Cobots},
  author={Peshkin, Michael and Colgate, J Edward},
  journal={Industrial Robot: An International Journal},
  volume={26},
  number={5},
  pages={335--341},
  year={1999},
  publisher={MCB UP Ltd}
}

@techreport{vdi2510part1,
  author      = {{Verein Deutscher Ingenieure}},
  title       = {{VDI 2510 Sheet 1: Automated Guided Vehicle Systems (AGVS) -- Infrastructure and Peripheral Installations}},
  institution = {VDI},
  number      = {VDI 2510 Sheet 1},
  address     = {Düsseldorf, Germany},
  year        = {2009},
  month       = dec
}

@article{franke2023identification,
  title={Identification of requirements and opportunities for new types of standardized interfaces for AGV systems based on the VDA 5050 concept},
  author={Franke, Sven and L{\"u}nsch, Dennis and Jost, Jana and Roidl, Moritz},
  journal={Logistics Journal: Proceedings},
  volume={2023},
  number={1},
  year={2023}
}

@inproceedings{franke2026m2x,
  title={M2X: An Interface for Communication between Mobile Robots and Peripherals},
  author={Franke, Sven and Luensch, Dennis and Enke, Constantin and Junghans, Susanne and Rutinowski, J{\'e}r{\^o}me and Kirchheim, Alice},
  booktitle={2026 IEEE International Systems Conference (SysCon)},
  pages={1--8},
  year={2026},
  organization={IEEE}
}

@inproceedings{taranta2021autonomous,
  title={An autonomous mobile robot navigation architecture for dynamic intralogistics},
  author={Taranta, David and Marques, Francisco and Louren{\c{c}}o, Andr{\'e} and Prates, Pedro Alexandre and Souto, Alexandre and Pinto, Eduardo and Barata, Jos{\'e}},
  booktitle={2021 IEEE 19th International Conference on Industrial Informatics (INDIN)},
  pages={1--6},
  year={2021},
  organization={IEEE}
}

@article{sperling2023classified,
  title={Classified AGV Material Flow and Layout Data Set for Multidisciplinary Investigation},
  author={Sperling, Marvin and Schulz, Benedikt and Enke, Constantin and Giebels, Diana and Furmans, Kai},
  journal={IEEE Access},
  volume={11},
  pages={94992--95007},
  year={2023},
  publisher={IEEE}
}

@misc{euMachineryRegulation2023,
  author       = {{European Parliament and Council of the European Union}},
  title        = {{Regulation (EU) 2023/1230 of 14 June 2023 on Machinery
                  and Repealing Directive 2006/42/EC and Council
                  Directive 73/361/EEC}},
  howpublished = {Official Journal of the European Union, L 165},
  pages        = {1--102},
  year         = {2023},
  url          = {https://eur-lex.europa.eu/eli/reg/2023/1230/oj}
}

@techreport{iso12100,
  author      = {{International Organization for Standardization}},
  title       = {{ISO 12100:2010 Safety of Machinery---General Principles
                 for Design---Risk Assessment and Risk Reduction}},
  institution = {ISO},
  address     = {Geneva, Switzerland},
  year        = {2010},
  url         = {https://www.iso.org/standard/51528.html}
}

@techreport{iso13849part1,
  author      = {{International Organization for Standardization}},
  title       = {{ISO 13849-1:2023 Safety of Machinery---Safety-Related
                 Parts of Control Systems---Part 1: General Principles
                 for Design}},
  institution = {ISO},
  address     = {Geneva, Switzerland},
  year        = {2023},
  url         = {https://www.iso.org/standard/73481.html}
}

@techreport{iec62061,
  author      = {{International Electrotechnical Commission}},
  title       = {{IEC 62061 Safety of Machinery---Functional Safety of
                 Safety-Related Control Systems}},
  institution = {IEC},
  number      = {IEC 62061:2021+AMD1:2024+AMD2:2026},
  address     = {Geneva, Switzerland},
  year        = {2021},
  url         = {https://webstore.iec.ch/en/publication/59927}
}

@techreport{iec60529,
  author      = {{International Electrotechnical Commission}},
  title       = {{IEC 60529 Degrees of Protection Provided by Enclosures
                 (IP Code)}},
  institution = {IEC},
  number      = {IEC 60529:1989+AMD1:1999+AMD2:2013},
  address     = {Geneva, Switzerland},
  year        = {2013},
  url         = {https://webstore.iec.ch/en/publication/2452}
}

@techreport{iso14644part14,
  author      = {{International Organization for Standardization}},
  title       = {{ISO 14644-14:2026 Cleanrooms and Associated Controlled
                 Environments---Part 14: Assessment of Suitability for Use
                 of Equipment by Airborne Particle Concentration}},
  institution = {ISO},
  address     = {Geneva, Switzerland},
  year        = {2026},
  url         = {https://www.iso.org/standard/91615.html}
}

@techreport{iec61340part5part1,
  author      = {{International Electrotechnical Commission}},
  title       = {{IEC 61340-5-1:2024 Electrostatics---Part 5-1: Protection
                 of Electronic Devices from Electrostatic Phenomena---
                 General Requirements}},
  institution = {IEC},
  address     = {Geneva, Switzerland},
  year        = {2024},
  url         = {https://webstore.iec.ch/en/publication/74748}
}

@misc{isoLogistics,
  author       = {{International Organization for Standardization}},
  title        = {Logistics},
  howpublished = {ISO Sector Overview},
  url          = {https://www.iso.org/sectors/transport/logistics},
  note         = {Accessed: Aug. 7, 2026}
}

@techreport{iso11683,
  author      = {{International Organization for Standardization}},
  title       = {{ISO 11683:1997 Packaging---Tactile Warnings of
                 Danger---Requirements}},
  institution = {ISO},
  address     = {Geneva, Switzerland},
  year        = {1997},
  month       = oct,
  note        = {Second edition; confirmed in 2024},
  url         = {https://www.iso.org/standard/26907.html}
}

@techreport{iso8317,
  author      = {{International Organization for Standardization}},
  title       = {{ISO 8317:2015 Child-Resistant Packaging---Requirements
                 and Testing Procedures for Reclosable Packages}},
  institution = {ISO},
  address     = {Geneva, Switzerland},
  year        = {2015},
  month       = nov,
  note        = {Third edition; confirmed in 2021},
  url         = {https://www.iso.org/standard/61650.html}
}

@techreport{iso8611part1,
  author      = {{International Organization for Standardization}},
  title       = {{ISO 8611-1:2025 Pallets for Materials Handling---Flat
                 Pallets---Part 1: Test Methods}},
  institution = {ISO},
  address     = {Geneva, Switzerland},
  year        = {2025},
  month       = feb,
  note        = {Fourth edition},
  url         = {https://www.iso.org/standard/87543.html}
}

@techreport{dinEN13698part1,
  author      = {{DIN Deutsches Institut f{\"u}r Normung e. V.}},
  title       = {{DIN EN 13698-1:2004-01 Pallet Production
                 Specification---Part 1: Construction Specification for
                 800~mm $\times$ 1200~mm Flat Wooden Pallets; German
                 Version EN 13698-1:2003}},
  institution = {DIN},
  address     = {Berlin, Germany},
  year        = {2004},
  month       = jan,
  doi         = {10.31030/9429856},
  url         = {https://www.dinmedia.de/en/standard/din-en-13698-1/60040228}
}

@techreport{iso3691part4,
  author      = {{International Organization for Standardization}},
  title       = {{ISO 3691-4:2023 Industrial Trucks---Safety Requirements
                 and Verification---Part 4: Driverless Industrial Trucks
                 and Their Systems}},
  institution = {ISO},
  number      = {ISO 3691-4:2023},
  address     = {Geneva, Switzerland},
  edition     = {2},
  year        = {2023},
  month       = jun,
  url         = {https://www.iso.org/standard/83545.html}
}

@article{peters1996control,
  title={A control classification of automated guided vehicle systems},
  author={Peters, Brett A and Smith, Jeffrey S and Venkatesh, S},
  journal={International Journal of Industrial Engineering},
  volume={3},
  pages={29--39},
  year={1996},
  publisher={PUBLISHING HORIZONS}
}

@inproceedings{bostelman2019augv,
  title={A-Ugv Capabilities},
  author={Bostelman, Roger and Messina, Elena},
  booktitle={2019 Third IEEE International Conference on Robotic Computing (IRC)},
  pages={1--7},
  year={2019},
  organization={IEEE},
  doi={10.1109/IRC.2019.00130}
}

@inproceedings{rodseth2020taxonomy,
  title={A taxonomy for autonomy in industrial autonomous mobile robots including autonomous merchant ships},
  author={R{\o}dseth, {\O}rnulf Jan and Vagia, Marialena},
  booktitle={IOP conference series: materials science and engineering},
  volume={929},
  number={1},
  pages={012003},
  year={2020},
  organization={IOP Publishing}
}

@article{fottner2021autonomous,
  title={Autonomous systems in intralogistics: State of the art and future research challenges},
  author={Fottner, Johannes and Clauer, Dana and Hormes, Fabian and Freitag, Michael and Beinke, Thies and Overmeyer, Ludger and Gottwald, Simon Nicolas and Elbert, Ralf and Sarnow, Tessa and Schmidt, Thorsten and others},
  journal={Logistics Research},
  volume={14},
  number={1},
  pages={1--41},
  year={2021},
  publisher={Bremen: Bundesvereinigung Logistik (BVL)}
}

@inproceedings{kra2022levels,
  title={Levels of autonomy in production logistics: terminology and framework},
  author={Kr{\"a}, Michaela and Eckart, Leonard and Rito, Marinella and Schilp, Johannes},
  booktitle={Proceedings of the Conference on Production Systems and Logistics: CPSL 2022},
  pages={713--722},
  year={2022},
  organization={publish-Ing.}
}

@misc{agvnetwork,
  author       = {Alfredo Pastor Tella},
  title        = {AGV Manufacturers Worldwide},
  url          = {https://www.agvnetwork.com/automated-guided-vehicles-manufacturers},
  note         = {Accessed: Aug. 7, 2026}
}

@inproceedings{gasparetto2018unimate,
  title={From the unimate to the delta robot: the early decades of industrial robotics},
  author={Gasparetto, Alessandro and Scalera, Lorenzo},
  booktitle={Explorations in the History and Heritage of Machines and Mechanisms: Proceedings of the 2018 HMM IFToMM Symposium on History of Machines and Mechanisms},
  pages={284--295},
  year={2018},
  organization={Springer}
}

@article{center1984shakey,
  title={Shakey the robot},
  author={Nils J. Nilsson},
  year={1984},
  journal={SRI International Artificial Intelligence Center}
}

@article{belenkov1978adaptive,
  author  = {Belenkov, V. D. and Gusev, S. V. and Zotov, Yu. K. and
             Ruzhanskiy, V. I. and Timofeyev, A. V. and Frolov, V. M. and
             Yakubovich, V. A.},
  title   = {Adaptive System for Control of Autonomous Mobile Robot},
  journal = {Engineering Cybernetics},
  volume  = {16},
  number  = {6},
  pages   = {37--45},
  year    = {1978},
  month   = {Nov.--Dec.}
}

@article{james1940moon,
  author  = {James, D. L.},
  title   = {Moon of Delirium},
  journal = {Astounding Science-Fiction},
  volume  = {24},
  number  = {5},
  pages   = {30--42},
  year    = {1940},
  month   = jan,
  url     = {https://archive.org/details/Astounding_v24n05_1940-01_dtsg0318}
}

@inproceedings{thomas1974longitudinal,
  author    = {Thomas, P. D. and Hopkinson, J.},
  title     = {Longitudinal Control Strategy Derived from the Basic Safety Constraint},
  booktitle = {Conference on Control Aspects of New Forms of Guided Land Transport},
  series    = {IEE Conference Publication},
  number    = {117},
  pages     = {20--29},
  publisher = {Institution of Electrical Engineers},
  address   = {London, UK},
  year      = {1974},
  month     = aug
}

@misc{kukaMobileRobotics,
  author       = {{KUKA}},
  title        = {{Autonomous Mobile Robots (AMR) and Mobile Robotics for Intelligent Material Flow}},
  howpublished = {Product brochure},
  url          = {https://assets.kuka.com/asset/79c15c72-043f-4f28-8925-4529e0d674f5/}
}

@misc{agiloxOCF,
  author       = {{AGILOX}},
  title        = {{AGILOX OCF}},
  howpublished = {Product webpage},
  url          = {https://www.agilox.net/en/product/agilox-ocf/}
}

@misc{gebhardtKarisLight,
  author       = {{GEBHARDT}},
  title        = {{GEBHARDT KARIS Light}},
  howpublished = {Product webpage},
  url          = {https://gebhardt-group.com/en/products/automated-handling-systems/gebhardt-karis.html}
}

@misc{jungheinrichEKS215a,
  author       = {{Jungheinrich}},
  title        = {{EKS 215a}},
  howpublished = {Product fact sheet},
  url          = {https://media-live2.prod.scw.jungheinrichcloud.com/resource/blob/2455256/a314f69048742b62f323492ac8f23dbf/eks-215a-2021-factsheet-en-2026-06-pdf-data.pdf}
}

@misc{ekRoboticsXMove600,
  author       = {{ek robotics}},
  title        = {{X MOVE 600}},
  howpublished = {Product webpage},
  url          = {https://ek-robotics.com/en/transport-robots/x-move/}
}

@misc{agilexRangerMini3,
  author       = {{AgileX Robotics}},
  title        = {{Ranger Mini 3}},
  howpublished = {Product webpage},
  url          = {https://global.agilex.ai/products/ranger-mini-3}
}

@misc{neobotixMP400,
  author       = {{Neobotix}},
  title        = {{Mobile Robot MP-400}},
  howpublished = {Product webpage},
  url          = {https://www.neobotix-robots.com/products/mobile-robots/mobile-robot-mp-400}
}

@misc{eddyfiVersaTraxPSeries,
  author       = {{Eddyfi Technologies}},
  title        = {{VersaTrax P-Series: Technical Specifications}},
  howpublished = {Product specification},
  url          = {https://content.eddyfi.com/m/2bddc9ccc54a8312/original/VersaTrax-P-Series-Technical-Specifications.pdf}
}

@techreport{iso5053-1_2020,
  author       = {{International Organization for Standardization}},
  title        = {{ISO 5053-1:2020(en) Industrial trucks — Vocabulary — Part 1: Types of industrial trucks}},
  institution  = {ISO},
  year         = {2020},
  type         = {International Standard},
  number       = {ISO 5053-1:2020},
  address      = {Geneva, Switzerland},
  url         =  {https://www.iso.org/standard/75384.html}
}

@book{national2003technology,
  title={Technology development for army unmanned ground vehicles},
  author={National Research Council and Division on Engineering and Physical Sciences and Board on Army Science and Committee on Army Unmanned Ground Vehicle Technology},
  year={2003},
  publisher={National Academies Press}
}

@article{stocker2017review,
  title={Review of the current state of UAV regulations},
  author={St{\"o}cker, Claudia and Bennett, Rohan and Nex, Francesco and Gerke, Markus and Zevenbergen, Jaap},
  journal={Remote sensing},
  volume={9},
  number={5},
  pages={459},
  year={2017},
  publisher={MDPI}
}

@article{krippendorff2011computing,
  title={Computing Krippendorff's alpha-reliability},
  author={Krippendorff, Klaus},
  year={2011},
  journal={Upenn Libraries}
}

@article{landis1977application,
  title={An application of hierarchical kappa-type statistics in the assessment of majority agreement among multiple observers},
  author={Landis, J Richard and Koch, Gary G},
  journal={Biometrics},
  pages={363--374},
  year={1977},
  publisher={JSTOR}
}

@techreport{jordan2026humanoidNavigator,
  author      = {Jordan, Florian and Kraus, Werner and Eitel Lindermayr, Jochen and Mais, Franziska and Renz, Alexander and Schmidt, Simon},
  title       = {{Humanoid Capabilities Navigator}},
  institution = {Fraunhofer Institute for Manufacturing Engineering
                 and Automation IPA},
  type        = {White paper},
  year        = {2026},
  doi         = {10.24406/publica-7767},
  url         = {https://doi.org/10.24406/publica-7767}
}

@article{smithers1997autonomy,
  title={Autonomy in robots and other agents},
  author={Smithers, Tim},
  journal={Brain and cognition},
  volume={34},
  number={1},
  pages={88--106},
  year={1997},
  publisher={Elsevier}
}

@article{vernon2007survey,
  title={A survey of artificial cognitive systems: Implications for the autonomous development of mental capabilities in computational agents},
  author={Vernon, David and Metta, Giorgio and Sandini, Giulio},
  journal={IEEE transactions on evolutionary computation},
  volume={11},
  number={2},
  pages={151--180},
  year={2007},
  publisher={IEEE}
}

@article{chen2023warehouses,
  title={Warehouses without aisles: Layout design of a multi-deep rack climbing robotic system},
  author={Chen, Wanying Amanda and De Koster, Ren{\'e} and Gong, Yeming},
  journal={Transportation Research Part E: Logistics and Transportation Review},
  volume={179},
  pages={103281},
  year={2023},
  publisher={Elsevier}
}

@ARTICLE{10.3389/frobt.2026.1837981,
    AUTHOR={Franke, Sven  and Igelmann, Jan-Bernd  and Rutinowski, Jérôme  and Pauly, Markus },
    TITLE={Ambiguous definitions of industrial mobile robots: a survey of German-speaking experts},
    JOURNAL={Frontiers in Robotics and AI},
    VOLUME={Volume 13 - 2026},
    YEAR={2026},
    URL={https://www.frontiersin.org/journals/robotics-and-ai/articles/10.3389/frobt.2026.1837981},
    DOI={10.3389/frobt.2026.1837981},
    ISSN={2296-9144}
}

@techreport{heidelberg2024smes,
  author      = {{Heidelberger Druckmaschinen AG} and
                 {F.A.Z. Institute}},
  title       = {SMEs under Pressure: The Opportunities Offered by
                 Digitalization and Automation},
  institution = {Heidelberger Druckmaschinen AG and F.A.Z. Institute},
  year        = {2024},
  url         = {https://www.heidelberg.com/global/media/en/global_media/company___press_lounge/corporate/general/2024_2/pdf_28/20240418_survey-results-German-SMEs-under-pressure.pdf},
  urldate     = {2026-09-02}
}

@misc{euAIAct2024,
  author = {{European Parliament and Council of the European Union}},
  title  = {Regulation (EU) 2024/1689 Laying Down Harmonised Rules on Artificial Intelligence (Artificial Intelligence Act)},
  year   = {2024},
  note   = {Official Journal of the European Union, L 2024/1689},
  url    = {https://eur-lex.europa.eu/eli/reg/2024/1689/oj}
}
\bibliographystyle{IEEEtran}


 
\end{document}